\documentclass[letterpaper]{article}

\usepackage{aaai2027}
\usepackage[hyphens]{url}
\usepackage{graphicx}
\usepackage{natbib}
\usepackage{caption}
\usepackage{algorithm}
\usepackage{algorithmic}
\usepackage{array}
\usepackage{booktabs}

\usepackage{newfloat}
\usepackage{amssymb}
\usepackage{listings}
\DeclareCaptionStyle{ruled}{labelfont=normalfont,labelsep=colon,strut=off}
\floatstyle{ruled}
\newfloat{listing}{tb}{lst}{}
\floatname{listing}{Listing}

\usepackage{booktabs}

\usepackage{amsmath}
\usepackage{multirow}
\usepackage{makecell}
\usepackage{comment}

\usepackage[table]{xcolor}

\title{SYNERGY: Post-Hoc LLM-Generated Text Detection via Syntactic Embedding and Relational Geometry}

\author{
    Md Tawheedul Islam Bhuian,
    Md. Farhan Shadiq,
    Kyoung-Don Kang
}
\affiliations{
    \textsuperscript{\rm 1}School of Computing \\
  State University of New York at Binghamton

}

\begin{document}

\maketitle

\begin{abstract}
As large language models (LLMs) generate increasingly fluent and human-like text, LLM-generated text detection has become essential for preserving academic integrity, combating misinformation, and ensuring content provenance. Existing detectors face fundamental limitations: many rely on computationally expensive rewriting, require costly model training, or summarize entire documents into coarse representations that overlook fine-grained linguistic structure. We argue that the key distinction between human and machine writing lies not only in \emph{what} is written but also in \emph{how} grammatical relationships are internally represented by language models. Based on this, we propose {\sc Synergy}, a post-hoc LLM-generated text detection framework that characterizes the geometric organization of hidden representations associated with syntactic dependencies. Without backbone fine-tuning, gradient-based optimization, or rewriting, {\sc Synergy} captures localized structural patterns that distinguish human-written and LLM-generated text. Extensive experiments across diverse domains, LLMs, and adversarial edit scenarios demonstrate that {\sc Synergy} consistently achieves competitive performance. This indicate that geometry modeling of syntactic dependency representation provides a robust foundation for post-hoc LLM text detection by approaching the accuracy of fine-tuned methods while substantially reducing the computational costs.

\end{abstract}

\vspace{3pt}
\noindent\textbf{Code:} \url{https://github.com/Real-Time-Lab/synergy} \\

\section{Introduction}
\label{sec:intro}

Large language models (LLMs) can generate fluent, human-like text across domains including education, science, journalism, and online communication. As their outputs become increasingly difficult to distinguish from human writing, LLM-generated text detection has become challenging, creating substantial risks for academic assessment, content provenance, and the integrity of data collected from the web.

Existing detection methods make different trade-offs among accuracy, efficiency, and adaptability. Likelihood- and rank-based methods \citep{gehrmann2019gltr, su2023detectllm} avoid task-specific training but typically require access to token-level probabilities and are sensitive to the choice of scoring model. Perturbation and rewrite-based methods \citep{mitchell2023detectgpt, bao2024fast} boost detection signals by modifying or regenerating inputs, with the additional inference cost and reliance on an external generator. Fine-tuned detectors
\citep{verma2024ghostbuster, he2023mgtbench}
achieve high accuracy but require training and often learn generator- or domain-specific artifacts. Even some distance-learning methods retain
training or rewriting stages \citep{guo2024detective, zhou2026l2d}.

Latent space geometric representation offers a promising alternative. Hidden states in LLMs exhibit structured geometric organization \citep{valeriani2023geometry, park2024linear, skean2025layer}, and human-written text (HWT) and LLM-generated text (LGT) occupy distinct regions of representation space \citep{tulchinskii2023intrinsic}. Existing methods typically exploit global activation directions \citep{chen2025repreguard}, while syntax-aware approaches suggest that generation artifacts persist despite surface-level perturbations \citep{li2025prdetect}. However, collapsing an entire document into a single representation can obscure informative local structure, whereas modeling high-dimensional distributions for various syntactic patterns is statistically unreliable. Consequently, it remains unclear how to leverage local syntactic differences to build a calibrated detector without fine-tuning the backbone or rewriting the input text.

To address this problem, we make a simple geometric hypothesis: human authors and LLMs realize the same grammatical relation, such as a nominal subject, determiner, or adjectival modifier, through systematically different configurations of hidden states. For a given dependency relation, we consider the normalized representations of its head and child tokens. HWT and LGT then form two relation-specific point clouds in the representation space. Although these clouds may overlap, their centers and principal directions of variation need not coincide. Applying this framework across dependency relations reveals localized human–LLM discrepancies that are largely obscured when an entire document is collapsed into a single representation.

We propose {\sc Synergy} ({\sc Syn}tactic Embedding
and Relational GeometrY), a post-hoc framework for detecting LGT through \emph{hidden-layer syntactic dependency geometry}. {\sc Synergy} parses each document into dependency edges and represents each edge by concatenating the frozen hidden states of its child and head tokens. For every supported dependency relation with sufficient samples, it estimates separate mean vectors for HWT and LGT while sharing a covariance matrix regularized via analytic Ledoit–Wolf shrinkage \citep{ledoit2004well}. The resulting precision-weighted mean difference yields a closed-form linear discriminant. During inference, relation-level log-likelihood ratios are aggregated using Mahalanobis separation as confidence weights. Relations with insufficient samples fall back to a globally estimated covariance matrix to maintain statistical stability. Dependency relations contribute to the likelihood of HWT or LGT. They are aggregated into a document score for LGT detection. Unlike prior approaches, {\sc Synergy} requires no gradient-based optimization, backbone fine-tuning, rewriting, or access to proprietary LLM weights. Our contributions are as follows:

    \noindent \textbf{1.}
    We introduce {\sc Synergy}, a robust post-hoc framework that calibrates closed-form discriminants over frozen language-model representations, requiring neither backbone fine-tuning nor rewriting.

    \noindent \textbf{2.}
    We propose a novel dependency-conditioned representation of hidden-state geometry that captures syntactic differences between HWT and LGT while being interpretable in document-level aggregation.

    \noindent \textbf{3.}
    We conduct a comprehensive evaluation across domains, previous and frontier LLMs, adversarial edits, decoding strategies, and document lengths, along with ablations of the estimator, parser, structural representation, and sample efficiency.

    \noindent \textbf{4.}
    {\sc Synergy} outperforms strong zero-shot/post-hoc detectors in most cases and approaches fine-tuned baselines. It achieves $99.4\%$ average AUC and $96.8\%$ average $F_1$ score across domains, and $99.5\%$ average AUC across LLMs, while maintaining single forward pass, rewrite-free inference and requiring no gradient-based optimization.

\begin{figure*}[t]
    \centering
    \includegraphics[width=\textwidth]{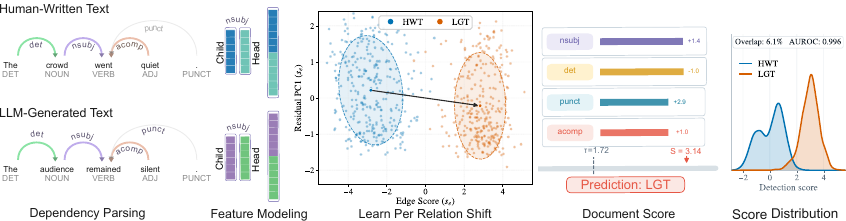}
    \caption{\textbf{Overview of the {\sc Synergy} framework.} We extract dependency-based structural features, model their relation-specific geometric distributions, project them onto a fused discriminant vector, and use the Mahalanobis distance to distinguish HWT from LGT. We aggregate relation-level scores into a document score $S$ and compare against a threshold $\tau$ for a final prediction.}
    \label{fig:synergy_framework}
\end{figure*}

\section{Related Work}
\label{sec:related}

\noindent \textbf{LLM-Generated Text Detection Paradigms:}
Existing LLM-generated text detectors fall into three categories: zero-shot, fine-tuning-based, and statistical post-hoc methods. Zero-shot detectors \citep{gehrmann2019gltr,mitchell2023detectgpt,hans2024binoculars,bao2024fast} score text using language-model probabilities, log-rank statistics, or perturbation-based criteria. DetectLLM unifies likelihood, log-rank ratio, and perturbation ratio scores for detection \citep{su2023detectllm}. DetectGPT measures log-probability drops under perturbations \citep{mitchell2023detectgpt}, while Fast-DetectGPT replaces repeated perturbations with a sampling-based approximation to reduce inference cost \citep{bao2024fast}. Binoculars contrasts the perplexities of two language models without requiring training data from the target generator \citep{hans2024binoculars}. Although training-free, these methods often require token probabilities, additional sampling, or carefully chosen surrogate models, and their calibration may degrade under domain shifts, unseen generators, or adversarial attacks \citep{dugan2024raid,wu2024detectrl}.

Fine-tuning-based methods instead learn discriminative representations from labeled data. RoBERTa fine-tunes a classifier on machine-generated text \citep{solaiman2019release}. RADAR trains a detector and paraphraser to improve robustness against rewriting attacks \citep{hu2023radar}, while Learn-to-Distance (L2D) learns a human--machine distance function from multiple rewrites \citep{zhou2026l2d}. Imitate-Before-Detect aligns a scorer with machine stylistic preferences before measuring style-conditioned probability curvature \citep{chen2025imbd}, and BARTScore formulates detection as a sequence-to-sequence scoring problem using conditional log-likelihoods from a pretrained BART model \citep{yuan2021bartscore}. These methods achieve strong in-domain accuracy but require gradient-based training and may overfit generator-specific artifacts.

Statistical post-hoc methods bridge these paradigms by extracting features or hidden representations from frozen models and applying statistical inference, avoiding model optimization while exploiting richer structural signals than zero-shot scores.

\noindent \textbf{Statistical Representation-Based Post-Hoc Detectors:}
Post-hoc detectors analyze geometric, statistical, or representation-level features extracted from surrogate models. Ghostbuster \citep{verma2024ghostbuster}, intrinsic-dimension estimation \citep{tulchinskii2023intrinsic}, diversity-based indicators \citep{basani2026diversity}, and distribution-testing methods \citep{zhang2024mmdmp} exploit complementary signals of machine generation.

Most closely related are representation-space detectors, which hypothesize that generation artifacts are encoded in hidden-state geometry. RepreGuard \citep{chen2025repreguard} estimates a discriminative activation direction from surrogate-model representations, whereas ProSSD \citep{xiong2026prossd} models part-of-speech-conditioned semantic and structural distributions. Syntax-aware methods, e.g., PRDetect \citep{li2025prdetect} further demonstrate the value of structural information.

{\sc Synergy} belongs to this representation-space paradigm but differs by modeling dependency-conditioned hidden representations as relation-specific geometric distributions. Rather than fine-tuning the language model, it fits closed-form statistical discriminants over frozen representations, requiring only a small labeled reference set for calibration.

\section{Method}
\label{sec:method}

\subsection{Preliminary}

\noindent \textbf{Notations:}
Let $T$ denote an input text of $n$ tokens $w_1,\dots,w_n$. A frozen language model maps each token $w_i$ to a penultimate-layer hidden state $h_i\in\mathbb{R}^{D}$. A dependency parser assigns each token a syntactic head $v\in\{1,\dots,n\}$ and a dependency relation $r\in\mathcal{R}$, where $\mathcal{R}$ denotes the parser's relation set. Let $\mathcal{C}=\{\mathrm{H},\mathrm{M}\}$ denote the class labels, where $\mathrm{H}$ and $\mathrm{M}$ represent human-written text (HWT) and LLM-generated text (LGT), respectively. Each text $T$ has label $y\in\mathcal{C}$, and $c$ denotes a generic class index.

\noindent \textbf{Hypothesis:}
We hypothesize that, for each dependency relation $r$ (e.g., subject--verb or modifier--head), the conditional distribution of edge-level hidden-state features differs between HWT and LGT. Consequently, humans and language models realize the same syntactic relation with systematically different representation geometry, thereby providing a discriminative signal.

\noindent \textbf{Problem Definition:}
We formulate LGT detection as a binary classification problem. Given a labeled reference set,
$
\mathcal{D}=\{(T_j,y_j)\}_{j=1}^{N},
$
containing examples from both classes, the goal is to construct a scoring function $S(\cdot)$ such that larger values of $S(T)$ indicate that an unseen text $T$ is LGT.

{\sc Synergy} illustrated in Figure~\ref{fig:synergy_framework} is described in the following. (A pseudo code is available in Appendix~\ref{sec:pseudo}.)

\subsection{Structural Features from Dependency Relations}
\label{sec:method-feature}

\noindent \textbf{Dependency Parsing:}
For each text, we extract its local syntactic structure using a dependency parser. The text is segmented into sentences, tokenized, part-of-speech tagged, and parsed, yielding one dependency tree per sentence. Each directed edge $e=(u,v)$ connects a child token $u$ to its syntactic head $v$. Let $\rho(e)\in\mathcal{R}$ denote the dependency relation associated with edge $e$, and let $\mathcal{E}(T)$ denote the set of valid dependency edges extracted from text $T$.

\noindent \textbf{Feature Extraction:}
For each dependency edge $e=(u,v)$, we extract the penultimate-layer hidden states corresponding to the child and head tokens from a frozen language model (e.g., RoBERTa~\citep{liu2019roberta}). When a word is split into multiple subword tokens, we use the hidden state of its first subword to align language-model representations with dependency-parser tokens. The edge representation is defined as
\begin{equation}
\phi(e)= [h_u;h_v] \in\mathbb{R}^{2D},
\label{eq:edge-features}
\end{equation}
where $[\cdot\,;\cdot]$ denotes vector concatenation. Concatenating the child and head representations captures their joint contextual state under the associated dependency relation.

To reduce feature magnitude variation, every edge representation is $\ell_2$ normalized,
\begin{equation}
\tilde{x}_e= \frac{\phi(e)}{{\|\phi(e)\|_2} } \in\mathbb{R}^{2D},
\label{eq:edge-normalization}
\end{equation}

thereby projecting all edge features onto the unit hypersphere. Although $\ell_2$ normalization constrains the features to lie on a manifold, we model them using a Gaussian approximation in the normalized embedding space. As shown in the next section, regularizing the covariance matrix resolves the theoretical rank-deficiency of the hypersphere projection while enabling closed-form discriminant estimation.

\subsection{Per-Relation Class-Conditional Gaussian Approximation}
\label{sec:method-gaussian-approx}

Different dependency relations capture distinct linguistic functions. We therefore model the hidden-state geometry of each relation separately. For each relation $r$, the normalized edge features are modeled by a class-conditional Gaussian with class-specific means and a covariance tied across the two classes, following Gaussian Discriminant Analysis (GDA) \cite{duda2001pattern,hastie2009elements}:
\begin{equation}
p\bigl(\tilde{x}_e \mid r,\, c\bigr) = \mathcal{N}\bigl(\tilde{x}_e;\,\mu_{c,r},\,\Sigma_r\bigr),
\label{eq:structure-gaussian}
\end{equation}
where $\mu_{\mathrm{H},r}$ and $\mu_{\mathrm{M},r}$ denote the human and machine class centers, respectively, and the tied covariance $\Sigma_r$ captures within-relation variability pooled across classes. Conditioning on $r$ ensures that human and machine text are compared within the same syntactic relation rather than forcing all dependency structures into a single global distribution.

\noindent \textbf{Parameter Estimation:}
For each dependency relation $r$, we collect all edges belonging to documents of class $c$,
\begin{equation}
\mathcal{E}_{c,r} = \bigcup_{j:\,y_j=c} \left\{ e\in\mathcal{E}(T_j): \rho(e)=r \right\},
\label{eq:fitting-edges}
\end{equation}
where $y_j$ is the label of document $T_j$. A relation is \emph{supported} if both classes contribute at least $n_{\min}$ edges, i.e., $\min_{c\in\mathcal{C}} |\mathcal{E}_{c,r}| \ge n_{\min}$.

For every supported relation, we estimate the class means and pooled within-class covariance as
\begin{equation}
\hat{\mu}_{c,r} =  \frac{1}{{|\mathcal{E}_{c,r}|}}\sum_{e\in\mathcal{E}_{c,r}} \tilde{x}_e,
\label{eq:rel-mean}
\end{equation}
\begin{equation}
\hat{\Sigma}_r = \frac{1}{N_r} \sum_{c\in\mathcal{C}} \sum_{e\in\mathcal{E}_{c,r}} (\tilde{x}_e-\hat{\mu}_{c,r}) (\tilde{x}_e-\hat{\mu}_{c,r})^{\!\top},
\label{eq:rel-tied-covariance}
\end{equation}
where $N_r = \sum_{c\in\mathcal{C}} |\mathcal{E}_{c,r}|$ is the total number of observations for relation $r$.

Because the feature dimension $d=2D$ may be large relative to $N_r$, we regularize the covariance estimate using Ledoit--Wolf shrinkage toward a scaled identity matrix~\cite{ledoit2004well}—an analytical formulation equivalent to Regularized Discriminant Analysis (RDA) \cite{friedman1989regularized,ledoit2004well}:
\begin{equation}
\hat{\Sigma}_{r,\gamma_r} = (1-\gamma_r)\hat{\Sigma}_r + \gamma_r \frac{\operatorname{Tr}(\hat{\Sigma}_r)}{d} I_d, \quad \gamma_r\in[0,1].
\label{eq:rel-shrinkage}
\end{equation}
In addition to preserving total variance and ensuring well-conditioned finite-sample estimation, shrinkage guarantees that $\hat{\Sigma}_{r,\gamma_r}$ is strictly positive definite and invertible on $\mathbb{R}^d$.

\subsection{Tied-Covariance Linear Discriminant}
\label{sec:method-tied-cov}

Under the shared-covariance Gaussian approximation in Eq.~\eqref{eq:structure-gaussian}, the Bayes-optimal decision rule for each dependency relation is linear (see Appendix~\ref{sec:supp-linear-discriminant} for a complete derivation). For a supported relation $r$, the relation-specific discriminant direction, and equal-prior decision center \cite{fisher1936use,mahalanobis1936generalized} are defined as
\begin{equation}
w_r = \hat{\Sigma}_{r,\gamma_r}^{-1} \bigl( \hat{\mu}_{\mathrm{M},r} - \hat{\mu}_{\mathrm{H},r} \bigr), \quad m_r = \tfrac{1}{2} \bigl( \hat{\mu}_{\mathrm{M},r} + \hat{\mu}_{\mathrm{H},r} \bigr).
\label{eq:rel-direction}
\end{equation}

The Mahalanobis distance class separation weight $\alpha_r$ measures the separation distance between class centers after whitening by the relation covariance, where larger values indicate stronger and more stable discriminative power:
\begin{align}
\alpha_r &= \sqrt{ \bigl( \hat{\mu}_{\mathrm{M},r} - \hat{\mu}_{\mathrm{H},r} \bigr)^{\!\top} \hat{\Sigma}_{r,\gamma_r}^{-1} \bigl( \hat{\mu}_{\mathrm{M},r} - \hat{\mu}_{\mathrm{H},r} \bigr) } \nonumber \\
&= \sqrt{ w_r^{\top} \bigl( \hat{\mu}_{\mathrm{M},r} - \hat{\mu}_{\mathrm{H},r} \bigr) }.
\label{eq:rel-weight}
\end{align}

For relations that fail the support criterion ($\min_{c\in\mathcal{C}} |\mathcal{E}_{c,r}| < n_{\min}$), we assign global fallback parameters $(w_\ast, m_\ast, \alpha_\ast)$ computed by pooling all edges from unsupported relations into a single relation-agnostic distribution. To formalize this unified treatment, we define the effective parameters for any relation $r\in\mathcal{R}$ as
\begin{equation}
(\bar{w}_r,\bar{m}_r,\bar{\alpha}_r) =
\begin{cases}
(w_r,m_r,\alpha_r), & \text{if } r \text{ is supported}, \\[2mm]
(w_\ast,m_\ast,\alpha_\ast), & \text{otherwise}.
\end{cases}
\label{eq:effective-params}
\end{equation}
All effective parameters are estimated once offline from the reference set $\mathcal{D}$.

\subsection{Detection Score}

\noindent\textbf{Edge Score:}
Each edge in an unseen text is scored by projecting its normalized feature onto the effective discriminant direction of its dependency relation:
\begin{equation}
s_e = \bar{w}_{\rho(e)}^{\top} \bigl( \tilde{x}_e - \bar{m}_{\rho(e)} \bigr).
\label{eq:edge-score}
\end{equation}
Positive values of $s_e$ provide evidence for LGT, whereas negative values favor HWT. Under the shared-covariance Gaussian model with equal class priors, $s_e$ coincides exactly with the Gaussian log-likelihood ratio between the effective machine and human distributions (Appendix~\ref{app:supp-decision-rule}),
\begin{equation}
s_e = \log \frac{ \bar{p}(\tilde{x}_e\mid\rho(e),\mathrm{M}) }{ \bar{p}(\tilde{x}_e\mid\rho(e),\mathrm{H}) }.
\label{eq:edge-llr}
\end{equation}

\noindent\textbf{Document Score:}
For a test text $T$, the final document score is computed as the reliability-weighted average of its individual edge scores,
\begin{equation}
S(T) = \frac{ \sum_{e\in\mathcal{E}(T)} \bar{\alpha}_{\rho(e)}\, s_e }{ \sum_{e\in\mathcal{E}(T)} \bar{\alpha}_{\rho(e)} }.
\label{eq:doc-score}
\end{equation}
Normalization makes $S(T)$ a per-edge average, preventing longer texts from receiving higher scores because they contain more dependency edges—effectively acting as a weighted Naive Bayes log-odds ensemble \cite{duda2001pattern,bishop2006pattern}. A text is classified as LGT if $S(T)>\tau$, where the decision threshold $\tau$ is selected from the reference set.

\noindent\textbf{Per-Relation Contribution.} Beyond binary classification, {\sc Synergy} provides syntactic decomposition by defining the contribution of dependency relation $r$ as
\begin{equation}
C_r(T) = \frac{ \bar{\alpha}_r \sum_{e\in\mathcal{E}(T):\,\rho(e)=r} s_e }{ \sum_{e\in\mathcal{E}(T)} \bar{\alpha}_{\rho(e)} }.
\label{eq:rel-contribution}
\end{equation}
These relation contributions form an exact additive decomposition of the document score
$\sum_{r\in\mathcal{R}} C_r(T) = S(T).$
Relations with the largest positive values of $C_r(T)$ contribute most strongly to an LGT detection, whereas those with the negative values provide the strongest evidence for HWT.

\section{Evaluation Setup}
\label{sec:experiments}

\begin{table*}[t]
\centering
\footnotesize
\setlength{\tabcolsep}{3pt}
\renewcommand{\arraystretch}{0.9}
\begin{tabular}{l *{18}{c}}
\toprule
\multirow{5}{*}{Method}
& \multicolumn{8}{c}{Multi Domain}
& \multicolumn{8}{c}{Multi LLM}
& \multicolumn{2}{c}{} \\
\cmidrule(lr){2-9} \cmidrule(lr){10-17}
& \multicolumn{2}{c}{arXiv} & \multicolumn{2}{c}{XSum} & \multicolumn{2}{c}{Writing} & \multicolumn{2}{c}{Review}
& \multicolumn{2}{c}{ChatGPT} & \multicolumn{2}{c}{Claude} & \multicolumn{2}{c}{PaLM} & \multicolumn{2}{c}{Llama-2}
& \multicolumn{2}{c}{Avg.} \\
\cmidrule(lr){2-3} \cmidrule(lr){4-5} \cmidrule(lr){6-7} \cmidrule(lr){8-9} \cmidrule(lr){10-11} \cmidrule(lr){12-13} \cmidrule(lr){14-15} \cmidrule(lr){16-17} \cmidrule(lr){18-19}
& AUC & F1 & AUC & F1 & AUC & F1 & AUC & F1 & AUC & F1 & AUC & F1 & AUC & F1 & AUC & F1 & AUC & F1 \\
\midrule
LRR & 66.2 & 54.6 & 48.1 & 35.4 & 52.9 & 34.1 & 70.3 & 61.5 & 53.5 & 29.2 & 41.2 & 15.0 & 61.3 & 47.8 & 77.6 & 66.2 & 58.9 & 43.0 \\
Likelihood & 62.8 & 52.7 & 43.5 & 36.5 & 59.3 & 53.0 & 70.6 & 64.3 & 58.9 & 53.6 & 38.1 & 6.0 & 63.9 & 51.0 & 73.1 & 61.7 & 58.8 & 47.4 \\
IDE & 68.5 & 58.6 & 75.6 & 63.6 & 20.0 & 0.8 & 48.6 & 32.3 & 39.4 & 22.8 & 50.1 & 39.3 & 66.1 & 57.4 & 57.3 & 46.9 & 53.2 & 40.2 \\
FDGPT & 67.9 & 57.8 & 58.8 & 49.7 & 71.9 & 63.3 & 75.7 & 70.6 & 70.3 & 60.2 & 35.5 & 13.7 & 81.5 & 73.4 & 86.6 & 79.2 & 68.5 & 58.5 \\
Binoculars & 78.9 & 73.3 & 72.7 & 68.3 & 85.8 & 82.0 & 87.0 & 81.3 & 87.2 & 80.5 & 48.7 & 33.0 & 93.3 & 87.1 & 95.8 & 90.5 & 81.2 & 74.5 \\
\midrule
RoBERTa & 68.9 & 48.5 & 76.5 & 69.2 & 69.9 & 68.7 & 78.7 & 71.3 & 70.1 & 66.9 & 61.6 & 59.7 & 76.1 & 67.9 & 85.1 & 71.3 & 73.3 & 65.4 \\
RADAR & 92.7 & 85.3 & 99.0 & 94.6 & 82.9 & 75.7 & 95.0 & 89.8 & 96.9 & 91.7 & 81.4 & 72.6 & 96.9 & 90.6 & 98.1 & 93.5 & 92.9 & 86.7 \\
BARTScore & 53.9 & 44.5 & 50.9 & 42.3 & 60.5 & 52.0 & 73.2 & 64.6 & 53.2 & 49.4 & 48.6 & 21.3 & 63.8 & 50.7 & 70.4 & 61.5 & 59.3 & 48.3 \\
ADGPT & 80.6 & 71.6 & 49.5 & 43.8 & 81.1 & 72.5 & 84.0 & 78.9 & 86.0 & 76.5 & 63.8 & 53.6 & 93.7 & 85.1 & 95.6 & 89.6 & 79.3 & 71.5 \\
Raidar & 83.1 & 73.6 & 92.5 & 84.0 & 79.5 & 70.9 & 87.9 & 79.3 & 84.6 & 75.2 & 83.1 & 73.9 & 87.4 & 79.2 & 88.9 & 79.3 & 85.9 & 76.9 \\
ImBD & \underline{98.0} & \underline{93.4} & \underline{99.3} & 95.9 & \underline{99.2} & 95.3 & \underline{99.6} & 96.0 & 99.0 & 95.3 & \underline{97.6} & \underline{92.0} & \underline{99.0} & \textbf{96.1} & \underline{99.7} & \underline{97.3} & \underline{98.9} & \underline{95.1} \\
\midrule
RepreGuard & 96.4 & 89.4 & 98.4 & 94.8 & 98.1 & 93.8 & 99.4 & \underline{97.6} & \underline{99.7} & 97.6 & 92.3 & 85.7 & 97.7 & 91.4 & \textbf{99.8} & \textbf{98.1} & 97.7 & 93.5 \\
ProSSD & 95.1 & 89.5 & 99.0 & \underline{97.0} & \underline{99.2} & \underline{96.7} & \underline{99.6} & 97.3 & 99.6 & \underline{98.2} & 94.9 & 87.8 & 97.5 & 91.8 & 99.2 & 96.7 & 98.0 & 94.4 \\
\textsc{Ours} & \textbf{98.5} & \textbf{93.7} & \textbf{99.9} & \textbf{98.2} & \textbf{99.5} & \textbf{97.1} & \textbf{99.9} & \textbf{98.2} & \textbf{99.9} & \textbf{99.0} & \textbf{99.1} & \textbf{95.3} & \textbf{99.1} & \underline{94.7} & \textbf{99.8} & \textbf{98.1} & \textbf{99.5} & \textbf{96.8} \\
\bottomrule
\end{tabular}
\caption{Detector performance across multiple domains (left) and multiple generators (right). \textbf{Bold}: best. \underline{Underlined}: second-best. Values are in \%. Methods are divided into zero-shot, rewrite/fine-tuning, and post-hoc groups by horizontal lines.}
\label{tab:domain-llm-in-dist}
\end{table*}

\noindent \textbf{Datasets:}
We evaluate on the DetectRL benchmark \citep{wu2024detectrl}, which spans academic abstracts (arXiv), news (XSum \citep{narayan-etal-2018-dont}), creative stories (Writing Prompts \citep{fan-etal-2018-hierarchical}), Yelp reviews \citep{xiang_charconv}, and diverse adversarial attacks through prompting, paraphrasing, and perturbations. For evaluation on frontier models, we additionally generate text using GPT-5.6 Luna, Claude Sonnet 5, Llama-4 Maverick, and DeepSeek-V4-Pro following the DetectRL protocol.

Motivated by RAID \citep{dugan2024raid}, we further evaluate
whether detector performance degrades on unseen generators and decoding strategies (cross-generator robustness).

Finally, we evaluate on L2R \citep{learning2rewrite2025}, comprising human-written text from 21 domains (e.g., academic, business, code, sports, and religion), while partitioning the domains into disjoint calibration and held-out sets.

\noindent \textbf{Baselines:}
We compare against representative methods from recent literature. Zero-shot baselines include DetectLLM-LRR \citep{su2023detectllm}, PHD-IDE \citep{tulchinskii2023intrinsic}, Fast-DetectGPT \citep{bao2024fast}, and Binoculars \citep{hans2024binoculars}. Fine-tuned and rewrite-based baselines include RoBERTa \citep{solaiman2019release}, BARTScore \citep{yuan2021bartscore}, RADAR \citep{hu2023radar}, RAIDAR \citep{mao2024raidar}, AdaDetectGPT \citep{zhou2025adadetectgpt}, ImBD \citep{chen2025imbd}, and L2D \citep{zhou2026l2d}. RepreGuard \citep{chen2025repreguard} and ProSSD \citep{xiong2026prossd} are state-of-the-art post-hoc detectors.

\noindent \textbf{Metrics:}
Following DetectRL \citep{wu2024detectrl}, we report ROC AUC and F1. All methods produce a scalar detection score per text sample. While AUC is computed directly from the raw scores, F1 uses a decision threshold, which we calibrated on the training split using Youden's $J$ statistic \cite{youden1950index} unless a baseline provides its own calibrated threshold. The resulting threshold is applied unchanged to the held-out test set. Most detection methods, including {\sc Synergy}, evaluate a given text sample in a single backbone pass, whereas methods such as Binoculars and L2D require multiple passes.

\noindent \textbf{Implementation Details:}
Unless otherwise stated, {\sc Synergy} extracts representations from the penultimate layer of a frozen RoBERTa-Base ($D=768$) \citep{liu2019roberta} with a maximum input length of 512 sub-word tokens and dependency parses generated by spaCy. Each dependency relation $r$ receives an independent tied-covariance discriminant when both classes provide at least $n_{\min}=30$ reference edges; otherwise, it shares a global all-relations covariance. Covariance matrices are regularized using analytic Ledoit--Wolf shrinkage without hyperparameter tuning. Both the transformer backbone and the dependency parser remain frozen. We follow the benchmark setup for in-distribution evaluation and assess out-of-distribution generalization by calibrating on a source setting and evaluating on a target.

\begin{table*}[htb]
\centering
\footnotesize
\setlength{\tabcolsep}{3pt}
\renewcommand{\arraystretch}{0.9}
\begin{tabular}{l *{18}{c}}
\toprule
\multirow{3}{*}{Method}
& \multicolumn{2}{c}{{}}
& \multicolumn{6}{c}{Human Attacks}
& \multicolumn{8}{c}{Machine Attacks}
& \multicolumn{2}{c}{} \\
\cmidrule(lr){4-9} \cmidrule(lr){10-17}
& \multicolumn{2}{c}{Direct} & \multicolumn{2}{c}{Paraph.} & \multicolumn{2}{c}{Perturb.} & \multicolumn{2}{c}{Mixing}
& \multicolumn{2}{c}{Prompt} & \multicolumn{2}{c}{Paraph.} & \multicolumn{2}{c}{Perturb.} & \multicolumn{2}{c}{Mixing}
& \multicolumn{2}{c}{Avg.} \\
\cmidrule(lr){2-3} \cmidrule(lr){4-5} \cmidrule(lr){6-7} \cmidrule(lr){8-9} \cmidrule(lr){10-11} \cmidrule(lr){12-13} \cmidrule(lr){14-15} \cmidrule(lr){16-17} \cmidrule(lr){18-19}
& AUC & F1 & AUC & F1 & AUC & F1 & AUC & F1 & AUC & F1 & AUC & F1 & AUC & F1 & AUC & F1 & AUC & F1 \\
\midrule
LRR & 78.2 & 69.8 & 80.0 & 71.8 & 96.6 & 90.6 & 86.6 & 78.0 & 74.6 & 62.2 & 61.5 & 45.4 & 37.2 & 2.8 & 51.5 & 30.2 & 70.8 & 56.4 \\
Likelihood & 85.5 & 77.4 & 85.3 & 75.9 & 99.3 & 96.4 & 91.5 & 84.4 & 81.5 & 70.6 & 64.9 & 54.2 & 27.9 & 0.4 & 59.1 & 41.2 & 74.4 & 62.6 \\
IDE & 47.0 & 38.7 & 31.4 & 66.5 & 46.8 & 33.3 & 46.0 & 28.9 & 46.3 & 38.3 & 60.5 & 51.9 & 52.6 & 41.7 & 63.8 & 47.3 & 49.3 & 43.3 \\
FDGPT & 88.3 & 81.5 & 84.7 & 76.1 & 98.3 & 93.6 & 92.2 & 83.2 & 84.4 & 76.9 & 73.2 & 66.2 & 44.6 & 24.6 & 69.4 & 58.5 & 79.4 & 70.1 \\
Binoculars & 93.3 & 88.7 & 89.7 & 81.8 & 96.7 & 93.4 & 92.7 & 87.7 & 90.2 & 84.9 & 80.2 & 74.2 & 73.5 & 68.6 & 87.3 & 80.7 & 88.0 & 82.5 \\
\midrule
RoBERTa & 76.1 & 61.1 & 47.6 & 33.1 & 68.1 & 49.7 & 63.3 & 50.7 & 74.4 & 60.1 & 83.2 & 72.4 & 59.9 & 61.3 & 76.8 & 69.6 & 68.7 & 57.3 \\
RADAR & 93.0 & 84.6 & 68.2 & 64.2 & 88.2 & 80.8 & 69.3 & 69.3 & 88.4 & 80.8 & 95.4 & 89.8 & 92.7 & 84.7 & 96.8 & 91.4 & 86.5 & 80.7 \\
BARTScore & 83.3 & 73.5 & 77.3 & 73.4 & 99.1 & 96.3 & 90.9 & 85.1 & 82.1 & 72.5 & 59.9 & 53.8 & 34.9 & 0.8 & 66.1 & 56.9 & 74.2 & 64.0 \\
ADGPT & 88.0 & 80.9 & 84.1 & 74.5 & 96.9 & 90.8 & 91.9 & 82.9 & 84.1 & 77.4 & 75.7 & 66.7 & 94.5 & 86.9 & 78.3 & 70.3 & 86.7 & 78.8 \\
Raidar & 83.4 & 74.8 & 79.0 & 72.3 & 92.2 & 84.2 & 79.0 & 74.4 & 81.1 & 73.3 & 79.4 & 69.4 & 90.9 & 83.2 & 83.9 & 72.0 & 83.6 & 75.4 \\
ImBD & \underline{98.7} & 94.0 & \textbf{98.6} & \textbf{93.5} & 99.8 & 98.2 & 98.6 & \underline{93.2} & \underline{98.7} & \underline{93.6} & \underline{98.5} & 93.5 & \textbf{100.0} & \textbf{99.5} & \underline{97.8} & \underline{92.4} & \underline{98.8} & \underline{94.7} \\
\midrule
RepreGuard & 98.4 & 93.1 & 96.3 & 89.2 & \underline{99.9} & \textbf{99.8} & \underline{98.8} & 93.1 & 95.9 & 90.3 & 97.8 & 92.1 & \underline{99.8} & \underline{98.0} & 97.4 & 91.5 & 98.0 & 93.4 \\
ProSSD & 98.6 & \underline{94.3} & 96.4 & 89.7 & \underline{99.9} & \underline{99.6} & 98.0 & 92.0 & 96.7 & 91.8 & 98.4 & \underline{94.5} & 98.5 & 95.5 & 96.9 & 91.7 & 97.9 & 93.6 \\
\textsc{Ours} & \textbf{99.5} & \textbf{97.3} & \underline{97.8} & \underline{92.4} & \textbf{100.0} & 99.5 & \textbf{99.3} & \textbf{96.2} & \textbf{99.0} & \textbf{95.4} & \textbf{99.3} & \textbf{96.4} & 99.7 & 97.8 & \textbf{98.8} & \textbf{95.3} & \textbf{99.2} & \textbf{96.3} \\

\bottomrule
\end{tabular}
\caption{Detector performance across various human and machine attack scenarios.}
\label{tab:attack-in-dist}
\end{table*}

\section{Results}

\subsection{In-Distribution Performance}

\noindent \textbf{Experiment on Diverse Domains:}
We first evaluate {\sc Synergy} on the four DetectRL domains \citep{wu2024detectrl}. As shown in Table~\ref{tab:domain-llm-in-dist} (left), {\sc Synergy} achieves the best overall performance, reaching $99.4\%$ AUC and $96.8\%$ F1. Zero-shot detectors degrade substantially across multiple domains and generators, with the strongest baseline, Binoculars, achieving only $81.1\%$ average AUC. {\sc Synergy} also outperforms fine-tuned methods such as ImBD and RAIDAR without fine-tuning or rewriting, and improves over the closest post-hoc baseline, ProSSD, by $1.2$ AUC and $1.7$ F1 points, demonstrating the value of dependency-conditioned hidden-state geometry.

\vspace{0.2em}
\noindent \textbf{Experiment on Different Generators:}
Following the DetectRL protocol, we evaluate across diverse  generators and prompting strategies. Table~\ref{tab:domain-llm-in-dist} (right) shows that {\sc Synergy} again achieves the best average performance, with $99.5\%$ AUC and $96.8\%$ F1, outperforming all zero-shot and post-hoc baselines and exceeding ImBD by $0.7$ AUC and $1.6$ F1 points. On frontier LLMs, {\sc Synergy} outperforms RepreGuard, ImBD, and all zero-shot methods in-distribution and in cross-generator AUC (Appendix~\ref{app:frontier-generators}). Across 10 open-weight generators (Appendix~\ref{app:open-source-generators}), {\sc Synergy} achieves the best average in-distribution AUC and F1 ($99.8\%$ and $99.2\%$) and the best cross-generator F1 ($94.9\%$), exceeding ProSSD by $1.5$ and RepreGuard by $3.4$ points.

\vspace{0.2em}
\noindent \textbf{Experiment on Adversarial Attacks:}
We further evaluate robustness on the DetectRL attack benchmark, including prompt attacks, paraphrasing, perturbations, and mixed attacks on both human- and machine-generated text. Table~\ref{tab:attack-in-dist} shows that {\sc Synergy} outperforms the baselines in most cases. Averaged across all conditions, it achieves $99.2\%$ AUC and $96.3\%$ F1, surpassing ImBD by $0.4$ AUC and $1.6$ F1 points. Relative to RepreGuard, the largest gains occur under machine prompt and machine paraphrasing, improving F1 by $5.1$ and $4.3$ points, respectively. These results indicate that dependency-conditioned hidden-state geometry remains discriminative under attacks spanning lexical, syntactic, and structural modifications.

\subsection{Out-of-Distribution Performance}

Table~\ref{tab:generalization-detectrl-grouped} evaluates generalization when calibration and test distributions differ across domains, generators, and attack types. {\sc Synergy} achieves the highest overall F1 of $87.5\%$, improving over RepreGuard by $3.0$ points and ImBD by $5.7$ points. In cross-domain transfer, {\sc Synergy} performs comparably in both AUC ($94.4\%$) and F1 ($79.4\%$), exceeding post-hoc baseline by $1.6$ F1 points. The gap between AUC and F1 suggests that relation-specific hidden-state geometry largely preserves the ranking of HWT and LGT across domains, while a decision threshold calibrated on the source domain transfers less reliably (Appendix~\ref{sec:limitations}).

Across unseen generators, {\sc Synergy} achieves the best average AUC of $97.5\%$, improving over RepreGuard by $1.0$ and ImBD by $1.7$ points, while its F1 of $87.0\%$ trails only RepreGuard ($88.0\%$). The results indicate that the learned representations generalize beyond the generators used for calibration. {\sc Synergy} also generalizes well to unseen attacks, achieving average F1 scores of $92.7\%$ and $90.9\%$ on human and machine attacks, respectively, compared with $89.4\%$ and $86.0\%$ for RepreGuard. Consistent gains across both attack categories demonstrate robustness to prompt and editing variations.

\subsection{Additional Results}

On the cross-domain benchmark of \citet{learning2rewrite2025}, {\sc Synergy} outperforms all zero-shot detectors and most supervised methods, trailing only L2D. Performance remains strong except on Code, where programming-language dependencies differ substantially from natural-language syntax (Appendix~\ref{app:diverse-domain-l2d}). Following RAID \citep{dugan2024raid}, we evaluate robustness to decoding strategies and repetition penalties, observing high AUC and F1 across chat and non-chat model families (Appendix~\ref{app:decoding-raid}). Finally, calibrating on medium-length documents and testing across shorter and longer inputs shows that {\sc Synergy} achieves the best average AUC on shorter texts while remaining competitive on longer ones (Appendix~\ref{app:length-detectrl}). Overall, it consistently outperforms zero-shot and post-hoc methods while approaching the strongest fine-tuned detectors across diverse benchmarks.

\begin{table}[t]
\centering
\footnotesize
\setlength{\tabcolsep}{1.15pt}
\renewcommand{\arraystretch}{1.0}
\begin{tabular}{@{}l*{10}{c}@{}}
\toprule
\multirow{2}{*}{Method}
& \multicolumn{2}{c}{Domain} & \multicolumn{2}{c}{LLM} & \multicolumn{2}{c}{H. Attack} & \multicolumn{2}{c}{M. Attack} & \multicolumn{2}{c}{Avg.} \\
\cmidrule(lr){2-3} \cmidrule(lr){4-5} \cmidrule(lr){6-7} \cmidrule(lr){8-9} \cmidrule(lr){10-11}
& AUC & F1 & AUC & F1 & AUC & F1 & AUC & F1 & AUC & F1 \\
\midrule
LRR & 59.4 & 42.5 & 58.4 & 40.4 & 85.4 & 76.0 & 60.6 & 41.3 & 65.9 & 50.1 \\
Likelihood & 59.1 & 47.4 & 58.5 & 41.8 & 90.4 & 79.4 & 63.8 & 39.9 & 67.9 & 52.1 \\
IDE & 53.2 & 27.2 & 53.2 & 41.3 & 42.8 & 41.6 & 54.1 & 43.3 & 50.8 & 38.3 \\
FDGPT & 68.6 & 59.9 & 68.5 & 56.9 & 90.9 & 79.9 & 72.0 & 60.4 & 75.0 & 64.3 \\
Binoculars & 81.1 & 76.3 & 81.3 & 72.6 & 93.1 & 85.4 & 84.9 & 77.7 & 85.1 & 78.0 \\
\midrule
RoBERTa & 73.5 & 61.6 & 73.2 & 61.0 & 63.8 & 46.8 & 74.1 & 54.9 & 71.1 & 56.1 \\
RADAR & 92.4 & \textbf{85.7} & 93.3 & 82.8 & 79.7 & 73.9 & 93.2 & 85.2 & 89.7 & 81.9 \\
BARTScore & 59.6 & 42.8 & 59.0 & 43.7 & 87.7 & 80.3 & 65.3 & 40.5 & 67.9 & 51.8 \\
ADGPT & 68.5 & 60.0 & 65.2 & 51.2 & 90.1 & 79.3 & 68.5 & 56.1 & 73.1 & 61.7 \\
RAIDAR & 74.5 & 64.0 & 74.4 & 63.0 & 75.1 & 71.1 & 79.0 & 68.8 & 75.8 & 66.7 \\
ImBD & 92.4 & 72.0 & 95.8 & 86.5 & 96.7 & 89.3 & 93.1 & 79.4 & 94.5 & 81.8 \\
\midrule
RepreGuard & \textbf{97.5} & 74.5 & \underline{96.5} & \textbf{88.0} & \underline{98.0} & 89.4 & \underline{94.8} & \underline{86.0} & \underline{96.7} & \underline{84.5} \\
ProSSD & 91.9 & 77.8 & 94.3 & 82.1 & 97.1 & \underline{89.7} & 93.2 & 84.6 & 94.1 & 83.5 \\
\textsc{Ours} & \underline{94.4} & \underline{79.4} & \textbf{97.5} & \underline{87.0} & \textbf{98.4} & \textbf{92.7} & \textbf{97.1} & \textbf{90.9} & \textbf{96.9} & \textbf{87.5} \\
\bottomrule
\end{tabular}
\caption{Out-of-distribution performance (\%) across categories of domains, LLMs, human attacks, and machine attacks. In each setting, detectors are calibrated or fine-tuned on each source and evaluated on every other target within the same category. Values are averaged across source--targets.}
\label{tab:generalization-detectrl-grouped}
\end{table}

\subsection{Ablation Study}
\label{sec:ablation}

\begin{table}[t]
\centering
\small
\setlength{\tabcolsep}{1.5pt}
\renewcommand{\arraystretch}{1.05}

\begin{tabular}{@{}lcccccccc@{}}
\toprule
\multirow{2}{*}{Setting}
& \multicolumn{2}{c}{arXiv}
& \multicolumn{2}{c}{XSum}
& \multicolumn{2}{c}{Writing}
& \multicolumn{2}{c}{Review} \\
\cmidrule(lr){2-3}
\cmidrule(lr){4-5}
\cmidrule(lr){6-7}
\cmidrule(l){8-9}
& AUC & $\mathrm{F}_1$
& AUC & $\mathrm{F}_1$
& AUC & $\mathrm{F}_1$
& AUC & $\mathrm{F}_1$ \\

\midrule
\multicolumn{9}{@{}l}{\textit{Syntactic Structure}} \\
\rowcolor{gray!15} Dependency Edges
& \textbf{98.5} & \textbf{93.7}
& \textbf{99.9} & \textbf{98.2}
& \textbf{99.5} & \textbf{97.1}
& \textbf{99.9} & \textbf{98.2} \\
Adjacent Token
& 97.7 & 91.9
& 99.6 & 97.7
& 99.1 & 95.7
& 99.7 & 97.4 \\
Random Edges
& \underline{97.9} & \underline{92.0}
& \underline{99.7} & \underline{97.8}
& \underline{99.2} & \underline{96.2}
& \underline{99.8} & \underline{97.5} \\

\midrule
\multicolumn{9}{@{}l}{\textit{Covariance Estimation}} \\
\rowcolor{gray!15} Per relation
& \textbf{98.5} & \textbf{93.7}
& \textbf{99.9} & \textbf{98.2}
& \textbf{99.5} & \textbf{97.1}
& \textbf{99.9} & \textbf{98.2} \\
Shared
& 96.6 & 90.8
& 99.7 & 97.3
& 98.5 & 95.1
& 99.5 & 96.9 \\

\midrule
\multicolumn{9}{@{}l}{\textit{LW Covariance Shrinkage}} \\
\rowcolor{gray!15} Analytic
& \textbf{98.5} & \textbf{93.7}
& \textbf{99.9} & \textbf{98.2}
& \textbf{99.5} & \textbf{97.1}
& \textbf{99.9} & \textbf{98.2} \\
$\gamma_r=0$
& 84.3 & \underline{87.6}
& 75.1 & 84.6
& 60.4 & 72.2
& 59.1 & 69.7 \\
$\gamma_r=1$
& \underline{86.9} & 73.7
& \underline{94.6} & \underline{86.3}
& \underline{92.5} & \underline{83.9}
& \underline{97.0} & \underline{91.3} \\

\midrule
\multicolumn{9}{@{}l}{\textit{Reference Set Size}} \\
\rowcolor{gray!15} Full
& \textbf{98.5} & \textbf{93.7}
& \textbf{99.9} & \textbf{98.2}
& \textbf{99.5} & \textbf{97.1}
& \textbf{99.9} & \textbf{98.2} \\
32
& 95.6 & 29.6
& 99.2 & 38.5
& 96.7 & 42.7
& 99.0 & 42.9 \\
128
& 97.6 & 76.8
& 99.6 & 71.6
& 98.8 & 74.9
& 99.7 & 76.3 \\
512
& \underline{98.2} & \underline{92.9}
& \underline{99.8} & \underline{96.5}
& \underline{99.2} & \underline{96.5}
& \underline{99.8} & \underline{97.9} \\

\midrule
\multicolumn{9}{@{}l}{\textit{Detector Backbone}} \\
\rowcolor{gray!15} RoBERTa-B
& 98.5 & \underline{93.7}
& \underline{99.9} & \underline{98.2}
& 99.5 & 97.1
& 99.9 & \underline{98.2} \\
RoBERTa-L
& \underline{98.7} & \textbf{94.6}
& \textbf{99.9} & \textbf{98.8}
& \textbf{99.8} & \textbf{98.0}
& \underline{99.9} & \textbf{98.5} \\
Llama-3.1-8B
& \textbf{99.0} & 92.9
& 99.6 & 95.7
& \underline{99.7} & \underline{98.0}
& \textbf{99.9} & 97.3 \\

\midrule
\multicolumn{9}{@{}l}{\textit{Edge Score Aggregation}} \\
\rowcolor{gray!15} Weighted
& \textbf{98.5} & 93.7
& \textbf{99.9} & \textbf{98.2}
& \textbf{99.5} & \textbf{97.1}
& \textbf{99.9} & \textbf{98.2} \\
Uniform
& 98.4 & \textbf{93.8}
& 99.8 & 97.9
& 99.3 & 96.7
& 99.8 & 98.1 \\

\bottomrule
\end{tabular}

\caption{Ablation studies across the DetectRL domains.}
\label{tab:combined-ablation}
\end{table}

\noindent \textbf{Syntactic Structure:} We evaluate whether incorporating syntactic structure improves detection over using frozen representations alone. We replace dependency edges with adjacent-token pairs or randomly paired tokens while keeping the backbone and estimator unchanged. Table~\ref{tab:combined-ablation} shows that dependency edges outperform both alternatives on every domain. Extending each edge to a three- or four-token dependency path lowers performance on every domain, as the longer concatenated features make covariance estimation less reliable (Appendix~\ref{app:additional-ablations}).

\vspace{0.2em}
\noindent \textbf{Per-Relation vs. Global Covariance:} Table~\ref{tab:combined-ablation} shows that estimating covariance separately for each dependency relation consistently outperforms using a single global covariance. This result supports our hypothesis that relation-specific covariance better captures the fine-grained geometry of individual dependency relations.

\vspace{0.2em}
\noindent \textbf{Shrinkage for High-Dimensional Covariance Estimation:} Table~\ref{tab:combined-ablation} demonstrates that covariance shrinkage is critical to our framework. Removing shrinkage ($\gamma=0$) substantially degrades performance, reducing AUC to $59.1$--$84.3\%$ across domains. Each relation is represented by $2D=1536$-dimensional feature vectors, but many dependency relations contain only a few thousand samples. Consequently, covariance estimation becomes ill-conditioned \citep{ledoit2004well}. At the opposite extreme ($\gamma=1$), the covariance matrix reduces to a scaled identity matrix. This ignores informative within-class feature correlations and degrades the performance, with AUC falling to $86.9$--$97.0\%$. In contrast, the analytic Ledoit--Wolf estimator automatically selects relation-specific shrinkage weights and achieves the best AUC and F1 on every domain.

\noindent \textbf{Reference Size Scaling:}
Table~\ref{tab:combined-ablation} evaluates detection performance under varying numbers of reference samples per class. {\sc Synergy} remains effective with as few as 512 samples per class. With 32 or 128 samples, AUC remains at least $95.6\%$, but F1 drops sharply (to $29.6$--$42.9\%$ with 32 samples), suggesting that score ranking is preserved while the decision threshold requires more reference samples to calibrate. Unlike fine-tuning approaches requiring gradient-based optimization, our closed-form discriminant only estimates first-order (Eq.~\eqref{eq:rel-mean}) and second-order (Eq.~\eqref{eq:rel-tied-covariance}) statistics, making calibration both compute and sample efficient.

\noindent \textbf{Detector Backbones:} Table~\ref{tab:combined-ablation} shows that both RoBERTa variants achieve higher F1 than Llama-3.1-8B on most domains, while all three backbones reach comparable AUC. RoBERTa-Large slightly outperforms RoBERTa-Base. By encoding each token using both its left and right context, RoBERTa can capture contextual and syntactic cues that are informative for binary discrimination. Modern LLMs such as Llama have higher feature dimensionality, which makes covariance estimation more ill-conditioned. Similarly,  we show robustness to different parsers in Appendix~\ref{app:additional-ablations}.

\vspace{0.2em}
\noindent \textbf{Edge Score Aggregation:} Table~\ref{tab:combined-ablation} shows that replacing the Mahalanobis separation weights $\alpha_r$ (Eq.~\eqref{eq:rel-weight}) with uniform weights slightly lowers AUC on all four domains and F1 on three of them, by at most $0.2$ AUC and $0.4$ F1 points. Separation-based weighting thus provides a small but consistent benefit by emphasizing relations whose classes are better separated.

\begin{table}[t]
\centering
\small
\setlength{\tabcolsep}{3pt}
\renewcommand{\arraystretch}{1.05}
\begin{tabular}{lrrrr}
\toprule
Detector & Latency & Peak GPU & Peak Host & Gen. \\
 & (ms) & (GiB) & (GiB) & Tokens \\
\midrule
FDGPT & 154.7 & 10.8 & 7.1  & 0 \\
Binoculars & 288.0 & 57.2 & 31.9 & 0 \\
ImBD     & 113.4 & 39.7 & 11.4 & 0 \\
L2D & 26{,}763.9 & 75.5 & 38.7 & 854 \\
RepreGuard & \underline{120.9} & \underline{37.3} & \underline{6.8}  & 0 \\
\midrule
\textsc{Ours}  & \textbf{24.1} & \textbf{1.2} & \textbf{2.4} & \textbf{0} \\
\bottomrule
\end{tabular}
\caption{Computational cost of LGT detectors.}
\label{tab:single-sample-cost}
\end{table}

\noindent \textbf{Computational Cost:}
We compare the computational cost of the strongest baselines from each categories. Measurements are conducted on the in-distribution arXiv dataset using batch size 1 and FP32 precision. We measure the latency, peak Host memory usage, and peak GPU memory usage from raw text input to the final detection score. We also measure the average number of auto-regressively generated tokens per sample. As shown in Table~\ref{tab:single-sample-cost}, {\sc Synergy} is substantially more efficient than all the baselines. By leveraging a lightweight, frozen backbone for feature extraction, {\sc Synergy} achieves a latency of just 24.1 ms per sample without generating additional tokens, requiring only 1.2 GiB of peak GPU memory and 2.4 GiB of peak host memory. In contrast, RepreGuard and ImBD require tens of GiB of peak GPU and host memory due to their reliance on billion-parameter surrogate models. Rewrite-based L2D method incur an even higher overhead: it generates an average of 854 tokens per sample, requires nearly twice the peak GPU memory of RepreGuard and ImBD, and introduces a latency that is over two orders of magnitude higher.

\section{Conclusion}

{\sc Synergy} is a post-hoc framework to detect LLM-generated text by modeling hidden-state geometry conditioned on dependency relations. Rather than collapsing a document into a single representation or relying on fine-tuning or rewriting, {\sc Synergy} treats each dependency edge as a local syntactic observation, estimates relation-specific HWT and LGT means with tied-covariance regularized by shrinkage, and aggregates the resulting log-likelihood ratios into a document-level score. Across diverse domains, generators, and adversarial editing scenarios, it outperforms existing zero-shot and post-hoc baselines in most cases, approaching fine-tuned methods that are substantially more expensive. These results suggest LGT differs from human writing not only in lexical statistics or global semantic representations, but also in the geometric organization of local syntactic structure within language-model representations. Future work includes more robust adaptation to severe domain shifts, and expanding {\sc Synergy} to multilingual and code corpora.

\section*{Acknowledgments}
This work was supported, in part, by NSF under Grant No. CNS-2326796.

\bibliography{aaai2027}

\clearpage
\appendix
\label{sec:supplementary}
\makeatletter

\setcounter{secnumdepth}{2}
\renewcommand{\thesection}{\Alph{section}}
\renewcommand{\thesubsection}{\thesection.\arabic{subsection}}

\makeatother

\section{Theoretical Justification}
\label{sec:supp-protocol}

\subsection{Derivation of the Linear Discriminant}
\label{sec:supp-linear-discriminant}

\vspace{0.5em}
\noindent\textbf{Proposition 1 (Linearity of the Regularized Discriminant).}
\textit{Let $\tilde{x}_e\in\mathbb{R}^{d}$ denote the normalized feature of an edge $e$ with dependency relation $r$. Under the empirical class-conditional Gaussian model parametrized by the regularized covariance matrix $\hat{\Sigma}_{r,\gamma_r}$ and sample class means $\hat{\mu}_{c,r}$,}
\begin{equation}
    p(\tilde{x}_e\mid r,c) = \mathcal{N}\bigl(\tilde{x}_e;\,\hat{\mu}_{c,r},\,\hat{\Sigma}_{r,\gamma_r}\bigr), \qquad c\in\{\mathrm{H},\mathrm{M}\},
    \label{eq:supp-gaussian-model}
\end{equation}
\textit{the machine-versus-human log-likelihood ratio $\ell_r(\tilde{x}_e) = \log \frac{p(\tilde{x}_e\mid r,\mathrm{M})}{p(\tilde{x}_e\mid r,\mathrm{H})}$ is linear in $\tilde{x}_e$:}
\begin{equation}
    \ell_r(\tilde{x}_e) = w_r^\top(\tilde{x}_e - m_r),
    \label{eq:supp-prop-result}
\end{equation}
\textit{where $w_r = \hat{\Sigma}_{r,\gamma_r}^{-1}(\hat{\mu}_{\mathrm{M},r} - \hat{\mu}_{\mathrm{H},r})$ is the precision-weighted discriminant direction and $m_r = \frac{1}{2}(\hat{\mu}_{\mathrm{M},r} + \hat{\mu}_{\mathrm{H},r})$ is the equal-prior decision center.}

\vspace{0.5em}
\noindent\textit{Proof.}
Because the features lie on a unit hypersphere and the feature dimension $d$ may exceed the sample size, the unregularized sample covariance $\hat{\Sigma}_r$ can be rank-deficient (positive semi-definite). Ledoit--Wolf shrinkage injects an isotropic identity term, ensuring that the regularized covariance $\hat{\Sigma}_{r,\gamma_r}$ is strictly positive definite and that its inverse precision matrix $\hat{P}_r = \hat{\Sigma}_{r,\gamma_r}^{-1}$ is well-defined and symmetric \citep{ledoit2004well}.

For a class $c\in\{\mathrm{H},\mathrm{M}\}$, the multivariate Gaussian density parametrized by the squared Mahalanobis distance \citep{mahalanobis1936generalized} is given by
\begin{align}
    p(\tilde{x}_e\mid r,c) &= (2\pi)^{-\frac{d}{2}}|\hat{\Sigma}_{r,\gamma_r}|^{-\frac{1}{2}} \nonumber \\
    &\quad \times \exp\left\{ -\frac{1}{2} (\tilde{x}_e-\hat{\mu}_{c,r})^\top \hat{P}_r (\tilde{x}_e-\hat{\mu}_{c,r}) \right\}.
    \label{eq:supp-gaussian-density}
\end{align}
Substituting the densities for class $\mathrm{M}$ and class $\mathrm{H}$ into the log-likelihood ratio cancels the shared normalization factor $(2\pi)^{-d/2}|\hat{\Sigma}_{r,\gamma_r}|^{-1/2}$, leaving the difference of the quadratic exponents:
\begin{align}
    \ell_r(\tilde{x}_e) &= -\frac{1}{2} (\tilde{x}_e-\hat{\mu}_{\mathrm{M},r})^\top \hat{P}_r (\tilde{x}_e-\hat{\mu}_{\mathrm{M},r}) \nonumber \\
    &\quad + \frac{1}{2} (\tilde{x}_e-\hat{\mu}_{\mathrm{H},r})^\top \hat{P}_r (\tilde{x}_e-\hat{\mu}_{\mathrm{H},r}) \nonumber \\
    &= \frac{1}{2} \Big[ (\tilde{x}_e-\hat{\mu}_{\mathrm{H},r})^\top \hat{P}_r (\tilde{x}_e-\hat{\mu}_{\mathrm{H},r}) \nonumber \\
    &\hspace{2.5em} - (\tilde{x}_e-\hat{\mu}_{\mathrm{M},r})^\top \hat{P}_r (\tilde{x}_e-\hat{\mu}_{\mathrm{M},r}) \Big].
    \label{eq:supp-llr-quadratic}
\end{align}

Expanding the quadratic form $(\tilde{x}_e-\mu)^\top \hat{P}_r(\tilde{x}_e-\mu)$ yields the identity
\begin{equation}
    (\tilde{x}_e-\mu)^\top \hat{P}_r(\tilde{x}_e-\mu) = \tilde{x}_e^\top \hat{P}_r\tilde{x}_e - 2\mu^\top \hat{P}_r\tilde{x}_e + \mu^\top \hat{P}_r\mu.
    \label{eq:supp-quadratic-expansion}
\end{equation}
Applying Eq.~\eqref{eq:supp-quadratic-expansion} to both class terms in Eq.~\eqref{eq:supp-llr-quadratic}, the shared quadratic term $\tilde{x}_e^\top \hat{P}_r\tilde{x}_e$ cancels entirely upon subtraction:
\begin{align}
    \ell_r(\tilde{x}_e) &= \frac{1}{2} \Big[ -2\hat{\mu}_{\mathrm{H},r}^\top \hat{P}_r\tilde{x}_e + \hat{\mu}_{\mathrm{H},r}^\top \hat{P}_r\hat{\mu}_{\mathrm{H},r} \nonumber \\
    &\hspace{3em} + 2\hat{\mu}_{\mathrm{M},r}^\top \hat{P}_r\tilde{x}_e - \hat{\mu}_{\mathrm{M},r}^\top \hat{P}_r\hat{\mu}_{\mathrm{M},r} \Big] \nonumber \\
    &= (\hat{\mu}_{\mathrm{M},r}-\hat{\mu}_{\mathrm{H},r})^\top \hat{P}_r\tilde{x}_e \nonumber \\
    &\quad + \frac{1}{2} \left[ \hat{\mu}_{\mathrm{H},r}^\top \hat{P}_r\hat{\mu}_{\mathrm{H},r} - \hat{\mu}_{\mathrm{M},r}^\top \hat{P}_r\hat{\mu}_{\mathrm{M},r} \right].
    \label{eq:supp-llr-expanded}
\end{align}

To simplify the constant term, we define the sample class-mean separation vector $\Delta_r = \hat{\mu}_{\mathrm{M},r}-\hat{\mu}_{\mathrm{H},r}$ and the midpoint $m_r = \frac{1}{2}(\hat{\mu}_{\mathrm{M},r}+\hat{\mu}_{\mathrm{H},r})$. Using the difference-of-squares identity for symmetric bilinear forms, the constant term reduces to
\begin{align}
    &\frac{1}{2} \left[ \hat{\mu}_{\mathrm{H},r}^\top \hat{P}_r\hat{\mu}_{\mathrm{H},r} - \hat{\mu}_{\mathrm{M},r}^\top \hat{P}_r\hat{\mu}_{\mathrm{M},r} \right] \nonumber \\
    &\qquad = -(\hat{\mu}_{\mathrm{M},r}-\hat{\mu}_{\mathrm{H},r})^\top \hat{P}_r \frac{\hat{\mu}_{\mathrm{M},r}+\hat{\mu}_{\mathrm{H},r}}{2} \nonumber \\
    &\qquad = -\Delta_r^\top \hat{P}_r m_r,
    \label{eq:supp-midpoint-identity}
\end{align}
where the cross terms cancel due to the symmetry of $\hat{P}_r$. Substituting Eq.~\eqref{eq:supp-midpoint-identity} back into Eq.~\eqref{eq:supp-llr-expanded} and factoring out $\Delta_r^\top \hat{P}_r$ gives
\begin{equation}
    \ell_r(\tilde{x}_e) = \Delta_r^\top \hat{P}_r\tilde{x}_e - \Delta_r^\top \hat{P}_r m_r = \Delta_r^\top \hat{P}_r (\tilde{x}_e-m_r).
    \label{eq:supp-centered-llr}
\end{equation}

Finally, defining the precision-weighted direction $w_r = \hat{P}_r\Delta_r = \hat{\Sigma}_{r,\gamma_r}^{-1}(\hat{\mu}_{\mathrm{M},r}-\hat{\mu}_{\mathrm{H},r})$ and invoking the symmetry of $\hat{P}_r$ ($\Delta_r^\top \hat{P}_r = w_r^\top$), we arrive at the exact linear form corresponding to Fisher's Linear Discriminant \citep{fisher1936use,duda2001pattern}:
\begin{equation}
    \ell_r(\tilde{x}_e) = w_r^\top(\tilde{x}_e-m_r). \hfill\blacksquare
    \label{eq:supp-linear-llr}
\end{equation}

\subsection{Decision Rule and Posterior Log-Odds}
\label{app:supp-decision-rule}

\vspace{0.5em}
\noindent\textbf{Proposition 2 (Bayes-Optimal Decision Boundary and Posterior Log-Odds).}
\textit{Let $s_e = w_r^\top(\tilde{x}_e - m_r)$ denote the empirical log-likelihood ratio score for an edge $e$ under dependency relation $r$, as derived in Proposition 1. For any prior class distribution $\{\pi_{\mathrm{H}}, \pi_{\mathrm{M}}\}$ over human and machine text, the posterior log-odds evaluate to an affine function of the score:}
\begin{equation}
    \log \frac{p(\mathrm{M}\mid\tilde{x}_e,r)}{p(\mathrm{H}\mid\tilde{x}_e,r)} = s_e + \log\frac{\pi_{\mathrm{M}}}{\pi_{\mathrm{H}}}.
    \label{eq:supp-posterior-odds}
\end{equation}
\textit{Under symmetric misclassification costs, the optimal Bayes decision boundary between machine-generated and human-written text remains strictly hyperplanar in the normalized feature space $\mathbb{R}^d$. In the special case of equal class priors ($\pi_{\mathrm{H}} = \pi_{\mathrm{M}}$), the optimal decision rule is determined entirely by the sign of the empirical score:}
\begin{equation}
    \boxed{
    s_e = w_r^\top(\tilde{x}_e-m_r),
    }
    \label{eq:supp-plugin-score}
\end{equation}
\begin{equation}
    \begin{aligned}
        s_e > 0 &\implies \text{LLM-generated text},\\
        s_e < 0 &\implies \text{Human-written text},\\
        s_e = 0 &\implies \text{Decision boundary}.
    \end{aligned}
    \label{eq:supp-score-sign}
\end{equation}

\vspace{0.5em}
\noindent\textit{Proof.}
Let $\pi_{\mathrm{H}} = p(\mathrm{H}\mid r)$ and $\pi_{\mathrm{M}} = p(\mathrm{M}\mid r)$ represent the prior probabilities of encountering human-written and LLM-generated text within dependency relation $r$. By Bayes' theorem \citep{duda2001pattern}, the posterior probability for a class $c \in \{\mathrm{H}, \mathrm{M}\}$ given the observed feature vector $\tilde{x}_e$ is expressed as
\begin{equation}
    p(c \mid \tilde{x}_e, r) = \frac{p(\tilde{x}_e \mid r, c)\pi_c}{p(\tilde{x}_e \mid r)},
    \label{eq:supp-bayes-theorem}
\end{equation}
where $p(\tilde{x}_e \mid r) = p(\tilde{x}_e \mid r, \mathrm{H})\pi_{\mathrm{H}} + p(\tilde{x}_e \mid r, \mathrm{M})\pi_{\mathrm{M}}$ is the marginal evidence.

Forming the ratio of the posterior probabilities between class $\mathrm{M}$ and class $\mathrm{H}$ cancels the shared normalization factor $p(\tilde{x}_e \mid r)$:
\begin{equation}
    \frac{p(\mathrm{M}\mid\tilde{x}_e,r)}{p(\mathrm{H}\mid\tilde{x}_e,r)} = \frac{p(\tilde{x}_e\mid r, \mathrm{M})}{p(\tilde{x}_e\mid r, \mathrm{H})} \cdot \frac{\pi_{\mathrm{M}}}{\pi_{\mathrm{H}}}.
    \label{eq:supp-posterior-ratio}
\end{equation}
Taking the natural logarithm (in nats) of Eq.~\eqref{eq:supp-posterior-ratio} separates the log-likelihood ratio from the log-prior ratio:
\begin{align}
    \log \frac{p(\mathrm{M}\mid\tilde{x}_e,r)}{p(\mathrm{H}\mid\tilde{x}_e,r)} &= \log \frac{p(\tilde{x}_e\mid r, \mathrm{M})}{p(\tilde{x}_e\mid r, \mathrm{H})} + \log \frac{\pi_{\mathrm{M}}}{\pi_{\mathrm{H}}} \nonumber \\
    &= \ell_r(\tilde{x}_e) + \log \frac{\pi_{\mathrm{M}}}{\pi_{\mathrm{H}}}.
    \label{eq:supp-log-odds-expansion}
\end{align}
Substituting the empirical score identity $s_e = \ell_r(\tilde{x}_e) = w_r^\top(\tilde{x}_e - m_r)$ from Proposition 1 into Eq.~\eqref{eq:supp-log-odds-expansion} yields the exact relationship in Eq.~\eqref{eq:supp-posterior-odds}.

Under symmetric 0--1 misclassification loss, minimizing the expected Bayes risk \citep{duda2001pattern,hastie2009elements} assigns an observation $\tilde{x}_e$ to class $\mathrm{M}$ if and only if $p(\mathrm{M}\mid\tilde{x}_e,r) > p(\mathrm{H}\mid\tilde{x}_e,r)$, which corresponds strictly to positive posterior log-odds. Setting Eq.~\eqref{eq:supp-posterior-odds} to zero defines the exact geometric decision boundary:
\begin{align}
    s_e + \log \frac{\pi_{\mathrm{M}}}{\pi_{\mathrm{H}}} = 0 &\implies w_r^\top(\tilde{x}_e - m_r) + \log \frac{\pi_{\mathrm{M}}}{\pi_{\mathrm{H}}} = 0 \nonumber \\
    &\implies w_r^\top \tilde{x}_e + b_r = 0,
    \label{eq:supp-hyperplane-eq}
\end{align}
where the scalar intercept is given by $b_r = \log(\pi_{\mathrm{M}}/\pi_{\mathrm{H}}) - w_r^\top m_r$. Because $w_r \in \mathbb{R}^d$ is a constant precision-weighted normal vector, Eq.~\eqref{eq:supp-hyperplane-eq} defines an affine hyperplane in $\mathbb{R}^d$ \citep{bishop2006pattern}. Thus, accommodating unequal class priors simply shifts the hyperplane along its normal vector $w_r$ without altering its linearity.

Finally, under the assumption of equal class priors ($\pi_{\mathrm{H}} = \pi_{\mathrm{M}}$), the log-prior ratio vanishes since $\log(\pi_{\mathrm{M}}/\pi_{\mathrm{H}}) = \log(1) = 0$. In this balanced setting, the posterior log-odds equal the empirical score $s_e$ directly, simplifying the optimal decision boundary to the sign condition presented in Eq.~\eqref{eq:supp-score-sign}. \hfill$\blacksquare$

\section{Pseudo Code}
\label{sec:pseudo}

Algorithm~\ref{alg:fit} summarizes the offline calibration procedure described in Sections \ref{sec:method-feature} - \ref{sec:method-tied-cov}. For each dependency relation, we collect the reference-set edges from both classes, estimate class-conditional mean and a shared covariance matrix, and regularize with analytic Ledoit--Wolf shrinkage. We then estimate the corresponding discriminant direction, decision center, and Mahalanobis-based separation weight. Relations with insufficient number of samples below a threshold use a global covariance.

Algorithm~\ref{alg:score} describes the inference process. Given an unseen text, the detector extracts its dependency edges, scores each edge using the effective parameters of its relation, and computes a reliability-weighted average. The output is a document-level detection score $S(T)$ together with an exact additive decomposition into relation-level contributions $C_r(T)$.

\begin{algorithm}[t]
\caption{{\sc Synergy}: Reference Calibration (offline)}
\label{alg:fit}
\begin{algorithmic}[1]
\REQUIRE Reference set $\mathcal{D}=\{(T_j,y_j)\}_{j=1}^{N}$; frozen encoder; dependency parser; minimum support $n_{\min}$
\ENSURE Relation parameters $\{(w_r,m_r,\alpha_r)\}_{r\in\mathcal{R}}$; fallback parameters $(w_\ast,m_\ast,\alpha_\ast)$
\FOR{each $(T_j,y_j)\in\mathcal{D}$}
\STATE Parse $T_j$ into dependency edges $\mathcal{E}(T_j)$ with relations $\rho(e)$
\FOR{each edge $e=(u,v)\in\mathcal{E}(T_j)$}
\STATE Form $\phi(e)=[h_u;h_v]$ from the frozen encoder's child/head hidden states (Eq.~\eqref{eq:edge-features})
\STATE $\tilde{x}_e \leftarrow \phi(e)/\|\phi(e)\|_2$ (Eq.~\eqref{eq:edge-normalization})
\STATE Append $\tilde{x}_e$ to $\mathcal{E}_{y_j,\rho(e)}$ (Eq.~\eqref{eq:fitting-edges})
\ENDFOR
\ENDFOR
\FOR{each relation $r\in\mathcal{R}$}
\IF{$\min_{c\in\{\mathrm{H},\mathrm{M}\}} |\mathcal{E}_{c,r}| \ge n_{\min}$}
\STATE Estimate class means $\hat{\mu}_{\mathrm{H},r},\hat{\mu}_{\mathrm{M},r}$ (Eq.~\eqref{eq:rel-mean})
\STATE Estimate pooled tied covariance $\hat{\Sigma}_r$ (Eq.~\eqref{eq:rel-tied-covariance})
\STATE Regularize: $\hat{\Sigma}_{r,\gamma_r} \leftarrow$ analytic Ledoit--Wolf shrinkage of $\hat{\Sigma}_r$ (Eq.~\eqref{eq:rel-shrinkage})
\STATE $w_r \leftarrow \hat{\Sigma}_{r,\gamma_r}^{-1}(\hat{\mu}_{\mathrm{M},r}-\hat{\mu}_{\mathrm{H},r})$; \; $m_r \leftarrow \tfrac{1}{2}(\hat{\mu}_{\mathrm{M},r}+\hat{\mu}_{\mathrm{H},r})$ (Eq.~\eqref{eq:rel-direction})
\STATE $\alpha_r \leftarrow \sqrt{w_r^{\top}(\hat{\mu}_{\mathrm{M},r}-\hat{\mu}_{\mathrm{H},r})}$ (Eq.~\eqref{eq:rel-weight})
\STATE Mark $r$ \emph{supported}
\ELSE
\STATE Mark $r$ \emph{unsupported}; add its edges to a pooled relation-agnostic set
\ENDIF
\ENDFOR
\STATE Execute lines 11--15 on the pooled unsupported edges to obtain $(w_\ast,m_\ast,\alpha_\ast)$
\RETURN $\{(w_r,m_r,\alpha_r)\}_{r \text{ supported}}$, $(w_\ast,m_\ast,\alpha_\ast)$
\end{algorithmic}
\end{algorithm}

\begin{algorithm}[t]
\caption{{\sc Synergy}: Detection Score (inference)}
\label{alg:score}
\begin{algorithmic}[1]
\REQUIRE Text $T$; calibrated $\{(w_r,m_r,\alpha_r)\}_{r\in\mathcal{R}}$, $(w_\ast,m_\ast,\alpha_\ast)$; decision threshold $\tau$
\ENSURE Document score $S(T)$; predicted label; per-relation contributions $\{C_r(T)\}$
\STATE Parse $T$ into dependency edges $\mathcal{E}(T)$
\STATE $\mathrm{num} \leftarrow 0$; $\mathrm{den} \leftarrow 0$
\FOR{each edge $e=(u,v)\in\mathcal{E}(T)$}
\STATE Form $\phi(e)$ and normalize to $\tilde{x}_e$ (Eqs.~\eqref{eq:edge-features}--\eqref{eq:edge-normalization})
\STATE Look up effective parameters $(\bar{w}_{\rho(e)},\bar{m}_{\rho(e)},\bar{\alpha}_{\rho(e)})$ (Eq.~\eqref{eq:effective-params})
\STATE $s_e \leftarrow \bar{w}_{\rho(e)}^{\top}(\tilde{x}_e - \bar{m}_{\rho(e)})$ (Eq.~\eqref{eq:edge-score})
\STATE $\mathrm{num} \leftarrow \mathrm{num} + \bar{\alpha}_{\rho(e)}\,s_e$; \; $\mathrm{den} \leftarrow \mathrm{den} + \bar{\alpha}_{\rho(e)}$
\ENDFOR
\STATE $S(T) \leftarrow \mathrm{num}/\mathrm{den}$ (Eq.~\eqref{eq:doc-score})
\FOR{each relation $r$ occurring in $\mathcal{E}(T)$}
\STATE $C_r(T) \leftarrow \bar{\alpha}_r \sum_{e\in\mathcal{E}(T):\,\rho(e)=r} s_e \big/ \mathrm{den}$ (Eq.~\eqref{eq:rel-contribution})
\ENDFOR
\STATE Predict LGT if $S(T) > \tau$, else HWT
\RETURN $S(T)$, predicted label, $\{C_r(T)\}$
\end{algorithmic}
\end{algorithm}

\section{Additional Results}

\subsection{Evaluation on Diverse Domains}
\label{app:diverse-domain-l2d}

Tables~\ref{tab:diverse-gpt-3-turbo}--\ref{tab:diverse-gemini-15-pro} compare \textsc{Synergy} on the L2D benchmark with results reported by \citet{zhou2026l2d}; all values except those for \textsc{Synergy}, RepreGuard, and ProSSD are taken directly from their paper. We additionally evaluate RepreGuard and ProSSD using their official implementations. On this benchmark, \textsc{Synergy} uses a frozen RoBERTa-Large backbone, matching ProSSD while RepreGuard uses Llama-3.1-8B. Across the 84 domain--generator settings, \textsc{Synergy} achieves an average AUC of 94.03\%, improving upon RepreGuard's 84.66\% average and outperforming or matching it in 73 of the 84 evaluations. It also exceeds ProSSD (92.45\%) on every generator average.

\textsc{Synergy} also outperforms the fine-tuned baseline ImBD in Tables \ref{tab:diverse-gpt-3-turbo}, \ref{tab:diverse-gpt-4o}, and \ref{tab:diverse-gemini-15-pro}. In Table~\ref{tab:diverse-gpt-3-turbo}, \textsc{Synergy} averages 92.18\% AUC, exceeding RepreGuard by 11.01 points and ImBD by 3.21 points. For GPT-4o (Table~\ref{tab:diverse-gpt-4o}), it obtains 90.81\% AUC and achieves over 12.90 points over RepreGuard, while remaining 2.64 points above ImBD. On Llama-3-70B-Instruct (Table~\ref{tab:diverse-llama-3-70b}), \textsc{Synergy} reaches 95.14\% AUC, outperforming RepreGuard by 9.95 points but trailing ImBD by 0.72 points. While L2D remains the strongest overall baseline at 96.55\% average AUC, it relies on multiple rewrites of the sample text and multiple fine-tuning steps of the backbone. \textsc{Synergy} remains competitive with fine-tuned detectors while using frozen representations, single forward pass and rewrite-free inference.

Overall, Tables~\ref{tab:diverse-gpt-3-turbo}--\ref{tab:diverse-gemini-15-pro} demonstrate that \textsc{Synergy} shows improved performance in natural language. However, a current limitation is its application to the code domain, where it achieves only 67.57\%--83.01\% AUC. Because programming languages possess a fundamentally different structural syntax, natural-language dependency relations do not transfer effectively. Adapting our method to capture code-specific structures remains an important direction for future work.

\subsection{Evaluation on Frontier Generators}
\label{app:frontier-generators}

\paragraph{Data Generation}
The preceding ablations evaluate the four generators originally included in the DetectRL benchmark \citep{wu2024detectrl}: ChatGPT, Claude-instant, Google-PaLM, and Llama-2-70B. To extend our evaluation to state-of-the-art models, we generate LGT using four recent proprietary and open-weight frontier generators: OpenAI GPT-5.6 Luna, Claude Sonnet 5, Llama-4 Maverick, and DeepSeek-V4 Pro. Each frontier generator uses the  HWTs and corresponding prompts from DetectRL, strictly adhering to the benchmark's original generation conditions. Furthermore, we constrain each generated output to match the sequence length of its corresponding HWT.

\paragraph{Evaluation Setup}
We follow the evaluation protocol described in Section~\ref{sec:experiments}. In-distribution performance is evaluated on the test split of the source generator, which encompasses texts from all four domains. To evaluate out-of-distribution performance, we apply the detector and the decision threshold calibrated on the source generator to the remaining three target generators.

\paragraph{Results}

Table~\ref{tab:multi-llm-sota} reports the in-distribution and out-of-distribution performance. \textsc{Synergy} achieves an average AUC of 99.81\% and an F1 score of 99.25\%, exceeding both the best post-hoc method, RepreGuard, and the supervised baseline, ImBD. Averaged over the cross-generator results, \textsc{Synergy}'s AUC remains high at 98.85\%, staying ahead of RepreGuard (97.83\%) and ImBD (95.62\%). Its F1 score is also competitive with RepreGuard's 90.35\%. Overall, the calculated detection score preserves the ordering of HWT and LGT even when the target generator changes. As a result, \textsc{Synergy} retains strong in-distribution and out-of-distribution generalization performance without requiring any architectural changes or generator-specific fine-tuning.

\begin{figure*}[t]
\centering
\includegraphics[width=\textwidth]{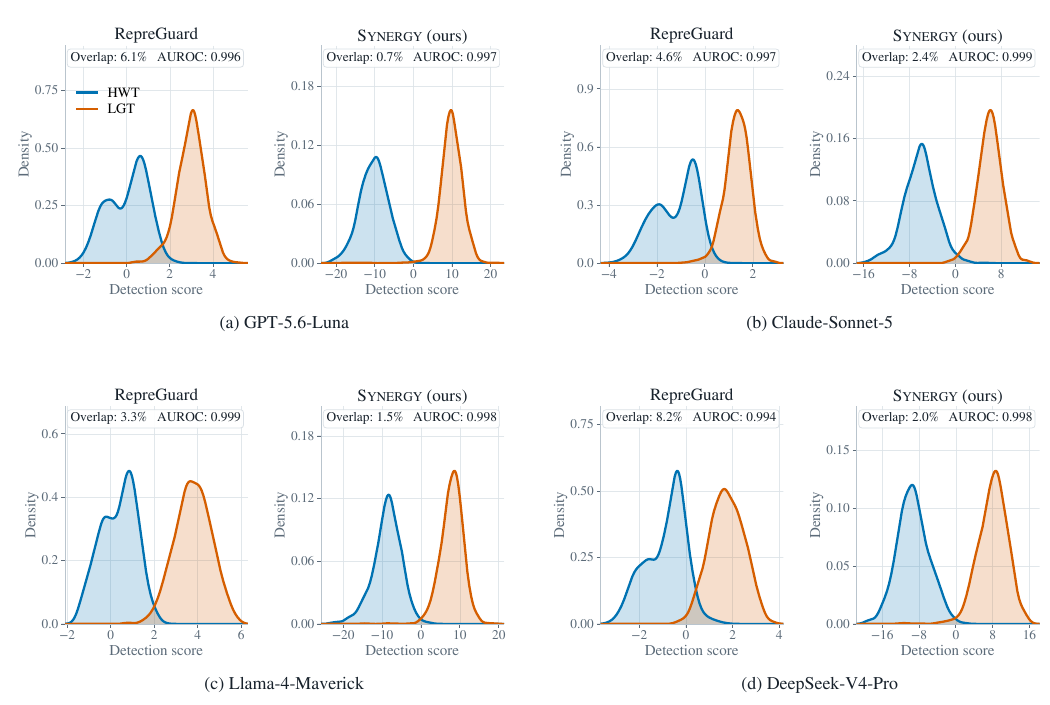}
\caption{\textbf{In-distribution score separation on four frontier generators.} Each pair of panels compares RepreGuard against \textsc{Synergy} on the same generator-specific test set. Density overlap denotes the shared area between the estimated HWT and LGT score distributions (lower is better), while AUROC quantifies overall detection performance.}
\label{fig:score-distributions-sota}
\end{figure*}

Figure~\ref{fig:score-distributions-sota} visualizes the in-distribution score distributions. Driven by the discriminant in Eq.~\eqref{eq:edge-score}, \textsc{Synergy}'s scores naturally center on opposite sides of zero, yielding significantly clearer separation between HWT and LGT distributions than the baselines.

\subsection{Evaluation on Open-Weight Generators}
\label{app:open-source-generators}

We further evaluate on 10 open-weight generators under the DetectRL multi-LLM setting: Mistral-7B, Qwen2.5-7B, phi-4, Qwen3.8-27B, Llama-3.3-70B, Gemma-4-31B, gpt-oss-120b, GLM-4.7, MiMo-V2.6, and MiniMax-M3. For in-distribution evaluation, each detector is calibrated and tested on text from the same generator. For out-of-distribution evaluation, the detector calibrated on one generator is applied to the other generators, and each target's F1 is averaged over the source generators.

Table~\ref{tab:opensource-llm-id} reports the in-distribution results. \textsc{Synergy} achieves the highest average AUC and F1 (99.8\% and 99.2\%), ahead of ProSSD (99.6\% and 98.3\%) and RepreGuard (99.3\% and 96.2\%). It matches or exceeds every baseline in F1 on all ten generators and achieves the highest AUC on nine of them. Zero-shot detectors are far less stable on recent models: Binoculars ranges from 99.9\% AUC on Llama-3.3-70B to 65.2\% on MiMo-V2.6. Table~\ref{tab:opensource-llm-ood} reports the out-of-distribution F1. \textsc{Synergy} again achieves the best average (94.9\%), improving over ProSSD by 1.5, RepreGuard by 3.4, and ImBD by 16.9 points, and is best on 8 of the 10 target generators, trailing RepreGuard on Mistral-7B and ImBD on Llama-3.3-70B. These results indicate that dependency-conditioned geometry remains discriminative across a broad range of open-weight model families and sizes.

\subsection{Evaluation on Different Decoding Settings}
\label{app:decoding-raid}

Table~\ref{tab:sampling-repetition} evaluates the in-distribution performance of \textsc{Synergy} across different decoding and repetition strategies, following the setup from the RAID benchmark \citep{dugan2024raid}. The evaluation encompasses six generators—three non-chat models (GPT-2, Mistral, and MPT) and three chat models (Llama-Chat, Mistral-Chat, and MPT-Chat)—tested under two decoding strategies and various repetition penalties. We excluded rewrite-based methods from evaluations due to compute. \textsc{Synergy} consistently outperforms the baselines, achieving an average AUC of 99.18\% and an average F1 score of 97.37\%. Notably, while the performance of existing zero-shot detectors degrades on LGT generated via sampling, \textsc{Synergy} remains robust across both sampling strategies and repetition penalties.

\subsection{Evaluation on Varying Sequence Lengths}
\label{app:length-detectrl}

Following DetectRL, we calibrate each detector on 180-word documents and evaluate them on test sets ranging from 20 to 360 words. This setup isolates the effect of document length while keeping calibration data fixed. Tables~\ref{tab:varying-length-shorter} and~\ref{tab:varying-length-longer} report AUC scores for sequence lengths below and above the calibration length, respectively.

\paragraph{Robustness to Shorter Documents}
In Table~\ref{tab:varying-length-shorter}, we first evaluate performance on documents shorter than the 180-word calibration length. While most detectors require longer sequences to maintain accuracy, \textsc{Synergy} remains remarkably effective on extremely short inputs: its AUC rises from 81.10\% at 20 words to 95.13\% at 60 words. Its advantage at 20 words is particularly notable, given that such brief documents provide very few dependency relations to aggregate.

\paragraph{Performance on Longer Documents}
We next apply the calibrated detectors to documents between 200 and 360 words. Although likelihood- and rank-based baselines benefit from the increased sequence length, \textsc{Synergy} consistently outperforms the post-hoc baseline RepreGuard and approaches the performance of the fine-tuned baseline ImBD, as shown in Table~\ref{tab:varying-length-longer}. These results demonstrate that while additional dependency edges help stabilize detection, performance gains plateau beyond 200 words once structural signals become sufficient.

\section{Additional Ablations}
\label{app:additional-ablations}
\subsection{Dependency Relation Analysis}

\begin{figure*}[t]\centering
  \includegraphics[width=\textwidth]{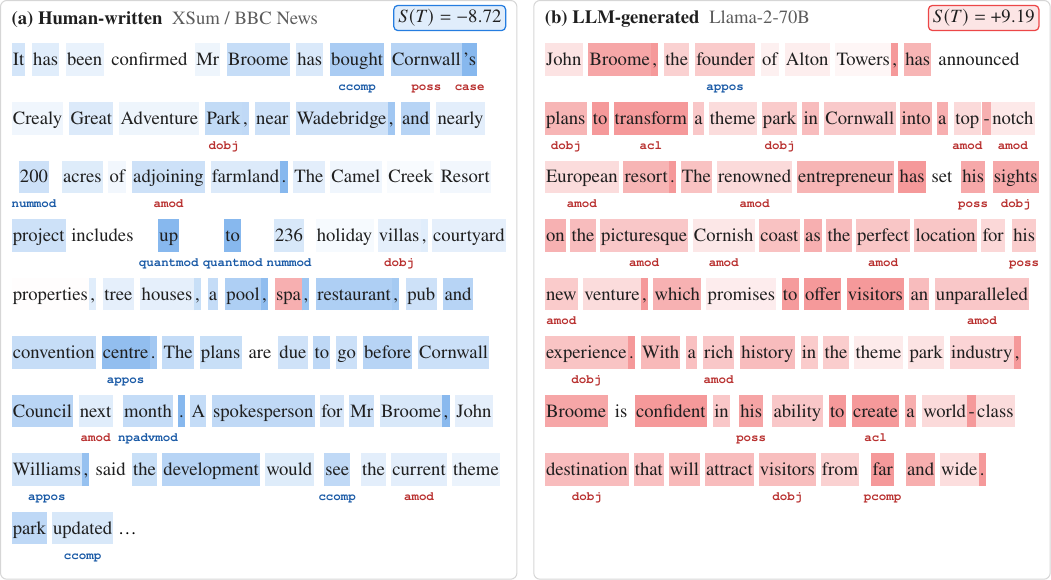}
  \caption{\textbf{An illustrative example.} (a) human-written article; (b) Llama-2-70B generation for the same story. Each word is shaded by the evidence $\alpha_r s_e$ of its child$\to$head dependency edge (blue:
  human-like, red: machine-like). Tags mark relations over-represented in human text (blue: \texttt{ccomp}, \texttt{appos}, \texttt{nummod}, \texttt{quantmod}, \ldots) or in LLM text (red: \texttt{amod}, \texttt{acl}, \texttt{poss},
  \texttt{dobj}, \ldots). $S(T)$ is the document score; the reference threshold is $\tau=-0.92$.}
  \label{fig:relation-examples}
  \end{figure*}

\begin{figure*}[tp]
\centering
\includegraphics[width=\textwidth]{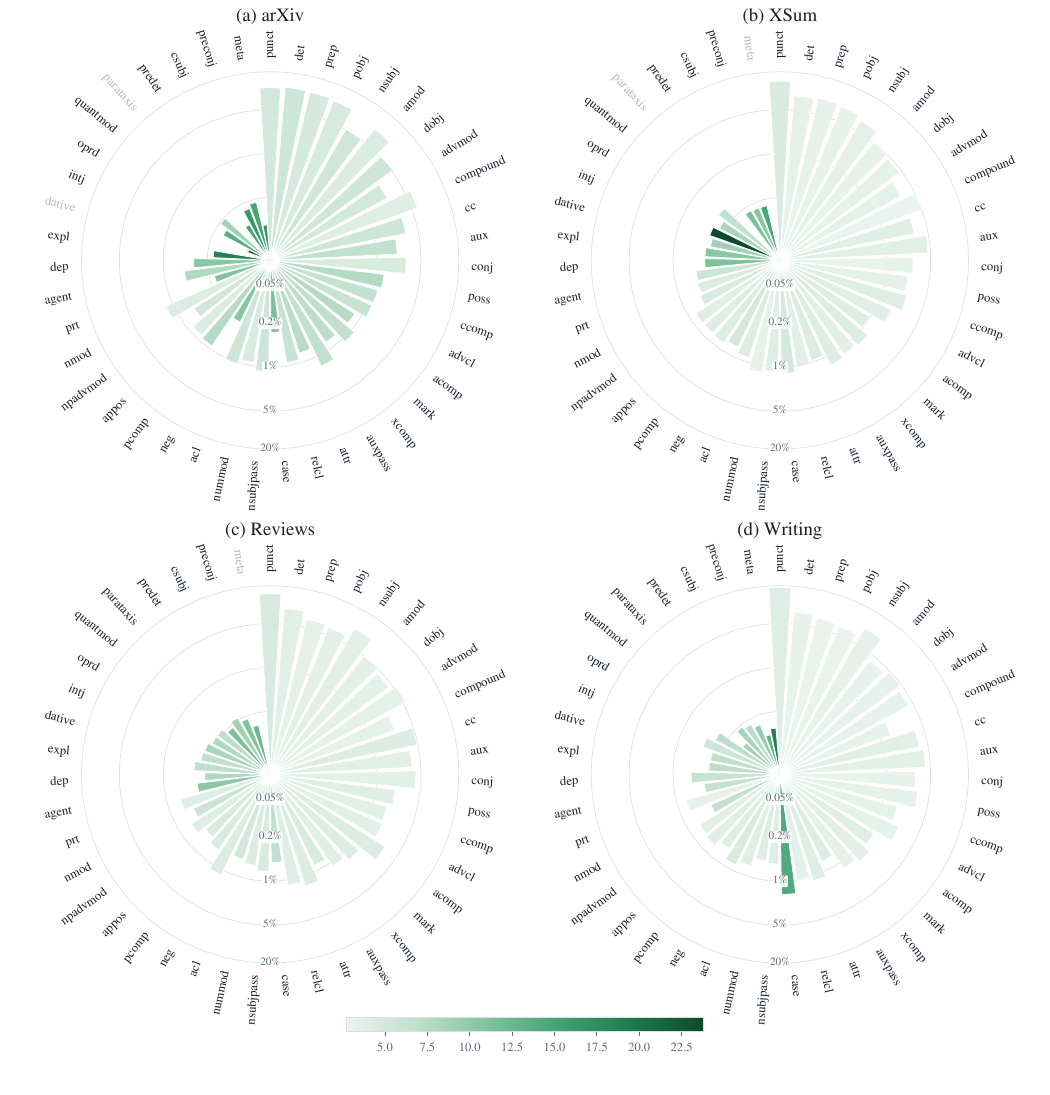}
\caption{\textbf{Contribution of dependency relations across four domains.} Each spoke represents a single dependency relation $r$. \textbf{Color} indicates the per-relation Mahalanobis separation weight (Eq.~\ref{eq:rel-weight}). \textbf{Bar length} denotes the proportional weight carried by that relation, defined as $C_r = 100 \cdot (\alpha_r n_r / \sum_{r'} \alpha_{r'} n_{r'})\%$, where $n_r$ is the number of relation-$r$ edges in the test cell. The radius uses a logarithmic scale, and gray labels mark relations that do not occur in a given domain.}
\label{fig:relation-importance}
\end{figure*}

Figure~\ref{fig:relation-importance} contrasts per-edge separation $\alpha_r$ with aggregate reliability weight. Frequent relations such as \texttt{punct}, \texttt{det}, \texttt{prep}, and \texttt{pobj} contribute most of the total weight because their evidence accumulates across many edges. Conversely, rare relations, including \texttt{intj}, \texttt{preconj}, and \texttt{meta}, exhibit higher separation per occurrence but are limited by their low frequency. The weighting scheme in Eq.~\eqref{eq:doc-score} balances these complementary sources of evidence by allowing common relations to provide baseline stability while enabling rare relations to contribute strong discriminative signals when present. Figure~\ref{fig:relation-examples} illustrates this evidence at the edge level on a paired XSum example. In the human-written article, nearly all edges carry human-like evidence, most strongly numeric and quantity modifiers (\texttt{nummod}, \texttt{quantmod}), clausal complements of reported speech (\texttt{ccomp}), and appositions (\texttt{appos}), yielding $S(T)=-8.72$. The Llama-2-70B generation of the same story instead accumulates machine-like evidence from stacked adjectival modifiers (e.g., \textit{renowned}, \textit{picturesque}, \textit{unparalleled}; \texttt{amod}), possessives (\texttt{poss}), and clausal modifiers (\texttt{acl}), yielding $S(T)=+9.19$. Both scores lie far from the reference threshold $\tau=-0.92$, showing that the document decision arises from consistent evidence across many edges rather than from a few isolated tokens.

\begin{center}
\begin{minipage}{\columnwidth}
\centering
\small
\setlength{\tabcolsep}{1.5pt}
\renewcommand{\arraystretch}{1.05}

\begin{tabular}{@{}lcccccccc@{}}
\toprule
\multirow{2}{*}{Setting}
& \multicolumn{2}{c}{arXiv}
& \multicolumn{2}{c}{XSum}
& \multicolumn{2}{c}{Writing}
& \multicolumn{2}{c}{Review} \\
\cmidrule(lr){2-3}
\cmidrule(lr){4-5}
\cmidrule(lr){6-7}
\cmidrule(l){8-9}
& AUC & $\mathrm{F}_1$
& AUC & $\mathrm{F}_1$
& AUC & $\mathrm{F}_1$
& AUC & $\mathrm{F}_1$ \\

\midrule
\multicolumn{9}{@{}l}{\textit{Dependency Path Length}} \\
\rowcolor{gray!15} 2
& \textbf{98.5} & \textbf{93.7}
& \textbf{99.9} & \textbf{98.2}
& \textbf{99.5} & \textbf{97.1}
& \textbf{99.9} & \textbf{98.2} \\
3
& \underline{98.1} & \underline{93.5}
& \underline{99.7} & 97.3
& \underline{99.1} & \underline{96.5}
& \underline{99.7} & \underline{97.9} \\
4
& 97.8 & 92.8
& 99.6 & \underline{97.4}
& 98.4 & 94.8
& 99.4 & 97.2 \\

\midrule
\multicolumn{9}{@{}l}{\textit{Dependency Parser}} \\
\rowcolor{gray!15} Small
& \underline{98.5} & \underline{93.7}
& \textbf{99.9} & 98.2
& 99.5 & \underline{97.1}
& 99.9 & 98.2 \\
Medium
& 98.4 & \textbf{94.4}
& \underline{99.9} & \textbf{98.5}
& \textbf{99.5} & \textbf{97.3}
& \textbf{99.9} & \underline{98.3} \\
Large
& \textbf{98.5} & \underline{93.7}
& \underline{99.9} & \underline{98.4}
& \underline{99.5} & 96.9
& \underline{99.9} & \textbf{98.3} \\

\bottomrule
\end{tabular}

\captionof{table}{Ablations on dependency path length and dependency parser size across the DetectRL domains.}
\label{tab:appendix-ablation}
\end{minipage}
\end{center}

\subsection{Dependency Path Length}
The default path length of 2 corresponds to a single child--head edge. As shown in Table~\ref{tab:appendix-ablation}, extending it to three tokens (child--head--grandparent) or four tokens (adding the great-grandparent) by concatenating their hidden states lowers performance on every domain, with the largest drop for four tokens on Writing ($1.1$ AUC and $2.3$ F1 points). Concatenation increases the feature dimension while the number of reference edges stays fixed, making covariance estimation less reliable.

\subsection{Parser Robustness}
{\sc Synergy} uses the spaCy English Web Small parser. Table~\ref{tab:appendix-ablation} shows that {\sc Synergy} is largely insensitive to the choice among the variants of spaCy dependency parser. Replacing the lightweight small model with the medium or large variants yields only negligible performance differences. This suggests that our dependency-geometry representation is robust to parser capacity and minor variations in parsing quality.

\section{Statistical Significance}
\label{sec:supp-significance}

We assess sampling variability using a paired, stratified document bootstrap across the arXiv, XSum, Writing, and Review domains. For each of $B = 2{,}000$ bootstrap iterations, HWT and LGT documents are resampled independently within each stratum, with identical resampling draws applied across all detectors to enable paired comparisons. Table~\ref{tab:multi-domain-significance-writing-review} reports the bootstrap mean $\pm$ standard deviation along with the performance differences between \textsc{Synergy} and each baseline. Across all settings, the standard deviation for \textsc{Synergy} remains remarkably small (ranging from $\pm 0.04$ to $\pm 0.55$).

\section{System Settings}
\label{app:system-settings}
All experiments were conducted on a Linux server equipped with NVIDIA H100 with 16 CPU cores and 256 GB RAM. This configuration was used for representation extraction, detector calibration, inference, and evaluation.

\section{Limitations and Future Work}
\label{sec:limitations}

While \textsc{Synergy} demonstrates strong detection performance, several limitations warrant discussion:

\paragraph{Supervision and Calibration Requirements}
Unlike zero-shot detectors, \textsc{Synergy} requires a labeled reference dataset containing both human-written text (HWT) and language-model generated text (LGT) to estimate relation-specific parameters and calibrate its decision threshold. Consequently, detector reliability depends on the coverage and representativeness of these reference data. Pronounced shifts in domain, author demographics, target generator, decoding strategy, or human editing may require threshold recalibration using representative validation samples.

\paragraph{Upstream Parser Dependency and Multilingual Transfer}
Our method relies directly on the accuracy and coverage of the underlying dependency parser. Structural errors or domain mismatches in the parser itself can propagate into relation-score estimations. Furthermore, because dependency taxonomies and relation distributions vary significantly across natural languages, parameters calibrated on English corpora do not automatically transfer to multilingual contexts.

\paragraph{Domain Constraints and Program Code}
Our evaluations are conducted on a finite set of English domains and generators, which cannot guarantee out-of-the-box robustness to unobserved future architectures. Additionally, natural-language dependency relations fail to model the formal abstract syntax trees and logic of programming code, resulting in lower performance on code domains.

\paragraph{Future Directions}
Extending \textsc{Synergy} to support cross-lingual syntax models and designing specialized structural representations for source code represent promising avenues for future work.

\section{Broader Impacts}
\label{sec:broader-impacts}

\paragraph{Positive Societal Applications}
Reliable text detection provides vital infrastructure for upholding academic integrity, supporting journalism, and tracking content provenance. Furthermore, because \textsc{Synergy} relies on frozen representations and single-pass scoring, its low computational overhead enables efficient, environmentally responsible, and accessible deployment without requiring high-end hardware.

\paragraph{Ethical Risks and Fairness}
A primary concern in automated detection is the risk of false positives. Authors whose writing style deviates from the calibration distribution---particularly non-native English speakers or specialists using technical jargon---may be disproportionately misclassified. To prevent unfair harm, \textsc{Synergy} should not serve as an autonomous arbiter in high-stakes scenarios. Responsible deployment requires representative calibration, subgroup auditing across diverse author demographics, and mandatory human-in-the-loop review.

\paragraph{Dual-Use and Responsible Disclosure}
While publishing detection mechanisms can potentially inform adversarial evasion techniques, the benefits of open scientific dissemination outweigh these risks. Transparent publication enables independent verification, rigorous stress testing, and community-driven progress toward more resilient defenses against synthetic misinformation.

\begin{table*}[t]
\centering
\small
\setlength{\tabcolsep}{1pt}
\renewcommand{\arraystretch}{1.1}
\begin{tabular}{lccccccccccccccc}
\toprule
Domain & Like. & LRR & IDE & BART & FDGPT & Bino. & RoB. & RADAR & ADGPT & RAIDAR & ImBD & L2D & Repre. & ProSSD & Ours \\
\midrule
AcademicResearch & 58.2 & 55.7 & 57.1 & 56.1 & 54.2 & 53.2 & 51.0 & 71.8 & 54.4 & 81.2 & 91.9 & \underline{94.8} & 78.0 & 92.1 & \textbf{96.0} \\
ArtCulture & 52.9 & 53.9 & 50.8 & 62.0 & 55.6 & 58.0 & 60.5 & 61.8 & 54.9 & 61.8 & 73.2 & \textbf{83.5} & 62.3 & 78.2 & \underline{82.1} \\
Business & 53.2 & 56.3 & 57.4 & 63.9 & 65.7 & 65.6 & 56.4 & 58.7 & 51.8 & 70.4 & 86.1 & \textbf{91.4} & 79.4 & 80.9 & \underline{86.9} \\
Code & 67.7 & 53.0 & 60.1 & 55.1 & 55.6 & 56.8 & 52.5 & 70.2 & 57.5 & 53.9 & 77.1 & \underline{90.6} & \textbf{90.8} & 71.8 & 75.4 \\
EducationMaterial & 56.1 & 81.3 & 70.5 & 80.8 & 78.5 & 70.7 & 70.8 & 84.7 & 55.7 & 96.1 & \textbf{99.6} & 97.3 & 53.4 & 97.9 & \underline{98.8} \\
Entertainment & 60.1 & 64.5 & 72.5 & 86.6 & 80.5 & 74.5 & 75.0 & 88.7 & 51.0 & 87.5 & 98.3 & 98.2 & 86.6 & \underline{98.5} & \textbf{99.6} \\
Environmental & 67.2 & 63.6 & 60.8 & 85.4 & 83.0 & 77.0 & 68.0 & 64.7 & 56.9 & 85.0 & \underline{93.2} & \textbf{98.4} & 90.7 & 91.3 & 92.5 \\
Finance & 54.6 & 60.8 & 61.8 & 81.9 & 73.0 & 69.9 & 67.8 & 64.7 & 50.7 & 75.0 & 95.6 & \textbf{98.7} & 96.2 & 96.1 & \underline{96.8} \\
FoodCusine & 56.9 & 53.4 & 52.4 & 73.9 & 63.9 & 62.5 & 56.2 & 52.6 & 56.9 & 73.5 & 86.9 & \textbf{96.9} & 78.6 & \underline{94.7} & \underline{94.7} \\
GovernmentPublic & 53.0 & 55.1 & 57.2 & 68.0 & 69.7 & 69.2 & 61.2 & 63.9 & 53.1 & 74.8 & \underline{90.3} & \textbf{92.3} & 66.7 & 81.8 & 88.5 \\
LegalDocument & 74.0 & 50.9 & 80.7 & 63.7 & 74.1 & 70.1 & 59.6 & 81.9 & 50.3 & 59.5 & \underline{99.1} & \textbf{99.4} & 85.0 & 93.7 & 97.8 \\
Literature & 54.1 & 52.0 & 70.5 & 64.5 & 63.4 & 55.0 & 63.7 & 86.6 & 65.3 & 78.4 & \underline{99.3} & \textbf{99.6} & 97.3 & 97.0 & 98.7 \\
MedicalText & 55.3 & 56.4 & 53.8 & 59.1 & 62.0 & 60.0 & 51.9 & 62.9 & 55.6 & 65.4 & 75.4 & \underline{82.8} & 64.6 & 78.1 & \textbf{83.7} \\
NewsArticle & 65.5 & 67.4 & 65.6 & 55.5 & 51.3 & 50.6 & 62.6 & 86.1 & 61.6 & 78.5 & 89.3 & \textbf{96.8} & 90.0 & \underline{96.5} & 93.8 \\
OnlineContent & 53.9 & 52.5 & 51.2 & 71.1 & 65.4 & 63.2 & 59.6 & 60.4 & 54.1 & 74.3 & 84.4 & \textbf{95.0} & \underline{93.8} & 90.6 & 91.2 \\
PersonalCommunication & 55.5 & 52.1 & 51.5 & 60.2 & 54.1 & 54.7 & 52.6 & 58.1 & 55.5 & 65.3 & 75.5 & \textbf{92.2} & \underline{88.7} & 82.6 & 86.1 \\
ProductReview & 62.5 & 62.8 & 55.3 & 80.3 & 68.8 & 67.5 & 61.1 & 59.1 & 52.9 & 72.8 & 88.0 & \textbf{97.1} & 82.5 & \underline{95.9} & 95.4 \\
Religious & 74.1 & 64.2 & 66.2 & 88.4 & 53.4 & 54.3 & 57.9 & 86.9 & 64.8 & 81.2 & \underline{97.0} & 95.7 & 83.7 & 94.0 & \textbf{97.8} \\
Sports & 51.1 & 53.1 & 51.0 & 52.2 & 58.4 & 59.2 & 56.1 & 60.6 & 52.7 & 66.4 & 82.1 & \textbf{91.0} & 75.6 & 78.2 & \underline{82.3} \\
TechnicalWriting & 59.4 & 55.9 & 56.9 & 59.4 & 55.5 & 53.7 & 51.6 & 73.9 & 51.9 & 81.8 & 94.4 & \textbf{99.4} & 86.3 & 92.2 & \underline{98.3} \\
TravelTourism & 59.0 & 53.8 & 57.1 & 60.0 & 55.0 & 52.5 & 53.1 & 74.1 & 50.3 & 82.4 & 91.7 & \underline{98.9} & 74.5 & 92.4 & \textbf{99.3} \\
\midrule
Average & 59.3 & 58.0 & 60.0 & 68.0 & 63.9 & 61.8 & 59.5 & 70.1 & 55.1 & 74.5 & 89.0 & \textbf{94.8} & 81.2 & 89.3 & \underline{92.2} \\
\bottomrule
\end{tabular}
\caption{\textbf{AUC scores of various detectors for detecting text generated by GPT-3.5 Turbo.}}
\label{tab:diverse-gpt-3-turbo}
\end{table*}

\begin{table*}[t]
\centering
\small
\setlength{\tabcolsep}{1pt}
\renewcommand{\arraystretch}{0.95}
\begin{tabular}{lccccccccccccccc}
\toprule
Domain & Like. & LRR & IDE & BART & FDGPT & Bino. & RoB. & RADAR & ADGPT & Raidar & ImBD & L2D & Repre. & ProSSD & Ours \\
\midrule
AcademicResearch & 52.7 & 50.3 & 55.7 & 65.1 & 64.8 & 63.9 & 51.6 & 63.7 & 51.2 & 82.1 & \underline{94.1} & \textbf{97.7} & 71.2 & 90.4 & 92.5 \\
ArtCulture & 50.0 & 51.8 & 50.4 & 63.8 & 59.0 & 60.5 & 57.0 & 56.0 & 60.5 & 66.0 & 76.2 & \textbf{87.1} & 61.2 & 79.4 & \underline{83.1} \\
Business & 56.2 & 57.8 & 56.2 & 63.4 & 67.5 & 67.5 & 51.2 & 54.0 & 50.6 & 63.6 & 84.8 & \textbf{93.2} & 84.7 & 84.7 & \underline{87.6} \\
Code & 56.3 & 64.1 & 55.1 & 64.6 & 68.1 & 67.9 & 58.9 & 55.4 & 50.2 & 60.5 & 80.6 & \textbf{93.2} & \underline{90.0} & 58.0 & 67.6 \\
EducationMaterial & 64.3 & 80.6 & 61.1 & 82.5 & 80.0 & 75.4 & 72.4 & 74.6 & 58.3 & 95.2 & \textbf{99.7} & \underline{99.6} & 47.6 & 98.4 & 98.6 \\
Entertainment & 69.4 & 65.9 & 59.5 & 84.6 & 82.6 & 81.8 & 66.8 & 79.3 & 52.5 & 85.5 & 98.2 & \textbf{99.3} & 81.8 & 97.6 & \underline{98.3} \\
Environmental & 75.0 & 63.8 & 58.5 & 88.5 & 84.8 & 81.8 & 62.2 & 57.1 & 51.6 & 86.1 & 87.9 & \textbf{98.5} & 92.9 & 94.8 & \underline{95.6} \\
Finance & 63.9 & 64.1 & 50.3 & 82.4 & 75.3 & 72.6 & 61.2 & 57.3 & 52.6 & 70.9 & 88.2 & \textbf{97.8} & 94.1 & \underline{95.8} & 95.2 \\
FoodCusine & 62.5 & 54.2 & 53.5 & 78.3 & 71.9 & 69.9 & 55.8 & 50.7 & 51.2 & 70.3 & 91.5 & \textbf{96.9} & 78.3 & \underline{95.3} & 94.8 \\
GovernmentPublic & 55.9 & 57.0 & 53.6 & 68.5 & 72.3 & 71.6 & 57.0 & 57.9 & 55.2 & 67.7 & \underline{90.9} & \textbf{94.4} & 64.7 & 83.4 & 87.3 \\
LegalDocument & 52.3 & 52.7 & 62.2 & 70.0 & 69.0 & 68.9 & 52.8 & 54.7 & 55.5 & 63.0 & \textbf{97.1} & \underline{93.9} & 63.3 & 85.0 & 91.0 \\
LiteratureCreativeWriting & 66.9 & 62.4 & 53.4 & 65.2 & 72.2 & 70.3 & 52.4 & 68.6 & 54.0 & 77.2 & 90.9 & 97.4 & \underline{97.5} & \textbf{98.4} & 97.2 \\
MedicalText & 57.3 & 50.7 & 54.8 & 63.4 & 66.1 & 63.3 & 52.9 & 56.4 & 50.6 & 68.4 & 78.9 & \textbf{84.6} & 59.2 & 81.2 & \underline{84.0} \\
NewsArticle & 51.2 & 57.8 & 52.9 & 60.0 & 60.5 & 60.3 & 51.5 & 78.4 & 51.7 & 78.5 & 90.2 & \textbf{98.6} & 80.4 & \underline{95.2} & 88.5 \\
OnlineContent & 55.4 & 57.0 & 51.3 & 70.0 & 71.1 & 68.4 & 57.7 & 57.4 & 52.6 & 65.7 & 79.9 & \textbf{95.6} & \underline{91.1} & 90.7 & 90.4 \\
PersonalCommunication & 53.9 & 52.0 & 0.0 & 57.1 & 62.3 & 61.6 & 51.1 & 51.8 & 51.5 & 59.8 & 67.0 & \textbf{87.3} & \underline{86.4} & 77.9 & 81.0 \\
ProductReview & 68.2 & 67.0 & 51.2 & 80.4 & 74.0 & 73.1 & 58.3 & 54.4 & 53.8 & 69.1 & 89.3 & \textbf{97.7} & 79.5 & \underline{95.6} & 94.4 \\
Religious & 66.6 & 59.3 & 56.6 & 89.2 & 52.1 & 50.9 & 58.5 & 76.3 & 55.7 & 72.5 & 96.9 & \textbf{99.0} & 80.2 & 92.9 & \underline{97.0} \\
Sports & 56.4 & 51.1 & 51.5 & 56.5 & 64.1 & 64.4 & 50.7 & 55.6 & 50.6 & 68.1 & 82.8 & \textbf{90.3} & 76.6 & 82.2 & \underline{83.7} \\
TechnicalWriting & 50.1 & 50.1 & 0.0 & 68.7 & 63.8 & 62.9 & 56.0 & 63.1 & 53.9 & 83.1 & 92.6 & \underline{98.3} & 88.7 & 97.9 & \textbf{99.6} \\
TravelTourism & 50.1 & 50.1 & 53.9 & 68.7 & 63.8 & 62.9 & 56.0 & 63.1 & 54.0 & 79.5 & 93.9 & \underline{98.5} & 66.8 & 98.1 & \textbf{99.9} \\
\midrule
Average & 58.8 & 58.1 & 49.6 & 71.0 & 68.8 & 67.6 & 56.8 & 61.2 & 53.2 & 73.0 & 88.2 & \textbf{95.2} & 77.9 & 89.2 & \underline{90.8} \\
\bottomrule
\end{tabular}
\caption{\textbf{AUC scores of various detectors for detecting text generated by GPT-4o.}}
\label{tab:diverse-gpt-4o}
\end{table*}

\begin{table*}[t]
\centering
\small
\setlength{\tabcolsep}{1pt}
\renewcommand{\arraystretch}{1.1}
\begin{tabular}{lccccccccccccccc}
\toprule
Domain & Like. & LRR & IDE & BART & FDGPT & Bino. & RoB. & RADAR & ADGPT & Raidar & ImBD & L2D & Repre. & ProSSD & Ours \\
\midrule
AcademicResearch & 68.6 & 59.7 & 52.2 & 62.5 & 79.3 & 78.6 & 52.8 & 71.8 & 51.4 & 63.4 & \underline{98.0} & \textbf{98.6} & 80.6 & 94.0 & 96.0 \\
ArtCulture & 64.3 & 63.5 & 64.3 & 64.0 & 82.9 & 83.5 & 53.8 & 58.6 & 62.6 & 63.0 & 90.2 & \textbf{94.5} & 76.4 & 89.7 & \underline{92.4} \\
Business & 75.6 & 73.5 & 59.9 & 70.9 & 84.0 & 84.6 & 51.3 & 51.7 & 62.8 & 72.2 & \underline{95.7} & \textbf{96.5} & 93.7 & 91.3 & 95.1 \\
Code & 55.4 & 63.1 & 57.4 & 62.0 & 76.5 & 76.1 & 55.6 & 62.1 & 56.1 & 72.3 & 88.6 & \textbf{95.1} & \underline{90.1} & 70.6 & 69.7 \\
EducationMaterial & 84.1 & 91.2 & 58.3 & 91.4 & 93.6 & 91.9 & 56.5 & 90.3 & 53.8 & 62.7 & \textbf{99.9} & \textbf{99.9} & 62.6 & 99.2 & \underline{99.5} \\
Entertainment & 93.3 & 81.5 & 58.7 & 94.0 & 97.9 & 97.8 & 80.2 & 86.2 & 59.0 & 62.9 & \underline{99.9} & \textbf{100.0} & 87.4 & 98.9 & 99.8 \\
Environmental & 91.4 & 83.8 & 53.7 & 91.7 & 96.2 & 95.3 & 73.8 & 60.2 & 51.5 & 71.9 & 97.3 & \textbf{99.0} & 96.6 & 96.0 & \underline{97.5} \\
Finance & 78.6 & 76.7 & 51.2 & 89.6 & 91.0 & 90.1 & 69.1 & 59.7 & 56.5 & 72.0 & 97.7 & \textbf{99.5} & 96.2 & \underline{98.7} & 98.5 \\
FoodCusine & 80.0 & 69.8 & 56.9 & 82.7 & 85.4 & 84.3 & 55.6 & 54.2 & 55.1 & 62.9 & 97.8 & \textbf{99.9} & 88.1 & \underline{98.4} & 98.3 \\
GovernmentPublic & 73.1 & 71.2 & 61.5 & 71.8 & 87.1 & 87.0 & 57.2 & 57.1 & 56.4 & 63.4 & \underline{96.1} & \textbf{97.2} & 77.5 & 94.5 & 94.8 \\
LegalDocument & 50.3 & 66.2 & 58.9 & 76.3 & 88.4 & 87.6 & 51.7 & 69.6 & 60.7 & 72.0 & \textbf{99.0} & 97.2 & 72.5 & 97.1 & \underline{97.5} \\
LiteratureCreativeWriting & 88.8 & 82.4 & 52.5 & 81.0 & 91.0 & 90.9 & 69.8 & 78.9 & 50.4 & 71.7 & \underline{99.1} & \textbf{99.2} & 98.3 & 98.8 & 98.6 \\
MedicalText & 76.1 & 67.9 & 57.1 & 64.8 & 80.9 & 79.6 & 55.2 & 62.1 & 52.1 & 63.3 & 91.4 & \textbf{93.7} & 73.2 & 88.6 & \underline{92.5} \\
NewsArticle & 68.8 & 58.3 & 56.3 & 65.2 & 83.9 & 82.6 & 64.3 & 85.7 & 63.1 & 62.9 & \underline{97.3} & \textbf{99.4} & 87.6 & 96.8 & 92.8 \\
OnlineContent & 78.0 & 73.2 & 53.4 & 85.0 & 91.8 & 91.5 & 63.4 & 58.4 & 61.1 & 71.7 & 92.6 & \textbf{97.3} & 92.9 & \underline{96.7} & 95.7 \\
PersonalCommunication & 69.1 & 62.5 & 59.0 & 60.7 & 77.0 & 76.1 & 53.5 & 52.2 & 59.6 & 71.8 & 83.8 & \textbf{95.0} & \underline{92.7} & 85.3 & 91.0 \\
ProductReview & 87.3 & 76.9 & 54.5 & 87.0 & 87.2 & 86.3 & 58.3 & 54.6 & 54.4 & 63.2 & 98.3 & \textbf{99.6} & 87.6 & \underline{99.0} & 98.7 \\
Religious & 59.9 & 50.5 & 50.6 & 92.7 & 74.0 & 72.4 & 55.9 & 81.4 & 61.7 & 72.9 & \textbf{99.5} & 94.3 & 77.1 & 98.5 & \underline{98.6} \\
Sports & 69.9 & 60.0 & 66.7 & 50.6 & 78.9 & 78.8 & 52.2 & 57.3 & 55.8 & 69.4 & \textbf{95.2} & \underline{93.9} & 86.7 & 88.5 & 91.4 \\
TechnicalWriting & 66.4 & 61.4 & 50.1 & 72.1 & 82.4 & 81.7 & 55.5 & 76.4 & 55.6 & 72.0 & 97.4 & \underline{99.8} & 94.2 & 98.4 & \textbf{99.9} \\
TravelTourism & 66.4 & 61.4 & 50.1 & 72.1 & 82.4 & 81.7 & 55.5 & 76.4 & 51.0 & 63.4 & 98.2 & \underline{99.6} & 76.8 & 97.2 & \textbf{99.9} \\
\midrule
Average & 73.6 & 69.3 & 56.4 & 75.6 & 85.3 & 84.7 & 59.1 & 66.9 & 56.7 & 67.8 & \underline{95.9} & \textbf{97.6} & 85.2 & 94.1 & 95.1 \\
\bottomrule
\end{tabular}
\caption{\textbf{AUC scores of various detectors for detecting text generated by Llama-3-70B-Instruct.}}
\label{tab:diverse-llama-3-70b}
\end{table*}

\begin{table*}[t]
\centering
\small
\setlength{\tabcolsep}{1pt}
\renewcommand{\arraystretch}{1.1}
\begin{tabular}{lccccccccccccccc}
\toprule
Domain & Like. & LRR & IDE & BART & FDGPT & Bino. & RoB. & RADAR & ADGPT & Raidar & ImBD & L2D & Repre. & ProSSD & Ours \\
\midrule
AcademicResearch & 95.6 & 78.3 & 69.5 & 51.6 & 99.2 & 98.9 & 72.4 & 78.7 & 54.1 & 79.4 & 98.9 & \underline{99.5} & 94.9 & \textbf{99.7} & 99.2 \\
ArtCulture & 80.7 & 77.4 & 89.0 & 58.6 & 98.2 & 97.5 & 86.2 & 50.6 & 66.4 & 57.7 & 91.3 & 95.5 & 96.7 & \textbf{99.4} & \underline{99.3} \\
Business & 89.9 & 85.1 & 76.6 & 50.6 & 98.1 & 97.8 & 79.1 & 57.2 & 78.4 & 70.3 & 87.2 & \underline{98.5} & \textbf{98.9} & 97.9 & \textbf{98.9} \\
Code & 56.7 & 67.0 & 68.3 & 61.8 & 82.9 & 80.5 & 84.2 & 58.5 & 57.9 & 56.7 & 82.0 & \textbf{97.9} & \underline{85.1} & 75.1 & 83.0 \\
EducationMaterial & \underline{99.8} & 98.9 & 60.7 & 87.1 & \textbf{100.0} & \textbf{100.0} & 88.9 & 91.1 & 85.9 & 96.8 & \textbf{100.0} & \textbf{100.0} & 91.9 & \textbf{100.0} & \textbf{100.0} \\
Entertainment & 99.5 & 91.6 & 68.9 & 86.0 & \textbf{100.0} & \textbf{100.0} & 62.5 & 91.1 & 86.3 & 92.7 & \textbf{100.0} & \textbf{100.0} & 98.3 & \underline{99.8} & 99.7 \\
Environmental & 97.2 & 93.1 & 50.6 & 77.5 & \textbf{99.8} & \underline{99.7} & 53.2 & 62.5 & 51.5 & 89.1 & 88.7 & \underline{99.7} & 97.8 & 92.3 & 99.6 \\
Finance & 93.0 & 87.3 & 54.8 & 74.5 & 99.1 & \underline{99.3} & 62.9 & 58.3 & 59.0 & 82.9 & 90.3 & \textbf{99.8} & 98.0 & 99.2 & \underline{99.3} \\
FoodCusine & 79.4 & 60.8 & 56.6 & 55.2 & 90.1 & 89.5 & 57.3 & 59.4 & 57.2 & 79.1 & \textbf{99.2} & \underline{98.6} & 92.6 & 97.8 & 98.4 \\
GovernmentPublic & 91.3 & 87.4 & 80.8 & 55.5 & 98.1 & 98.0 & 75.8 & 51.7 & 60.1 & 62.3 & \textbf{99.5} & 98.8 & 95.1 & \underline{98.9} & 98.7 \\
LegalDocument & 57.8 & 84.7 & 64.4 & 52.0 & 99.8 & 99.8 & 95.2 & 91.7 & 61.5 & 68.3 & 98.3 & \textbf{100.0} & 88.3 & \textbf{100.0} & \underline{99.9} \\
LiteratureCreativeWriting & 98.4 & 88.3 & 57.5 & 84.3 & 99.7 & 99.5 & 72.9 & 72.2 & 53.0 & 93.2 & 97.6 & \textbf{100.0} & 99.2 & \underline{99.9} & 99.6 \\
MedicalText & 95.4 & 85.5 & 77.5 & 55.6 & 98.4 & \underline{98.5} & 82.2 & 50.5 & 60.8 & 68.6 & 96.4 & 96.3 & 92.1 & 98.4 & \textbf{98.6} \\
NewsArticle & 91.1 & 70.5 & 61.2 & 61.7 & 98.7 & 99.1 & 53.8 & 92.6 & 81.0 & 82.7 & \underline{99.8} & \textbf{99.9} & 96.9 & 99.3 & 98.1 \\
OnlineContent & 79.1 & 72.8 & 52.4 & 55.0 & 95.1 & 94.1 & 56.8 & 63.6 & 70.2 & 78.6 & 83.4 & \textbf{97.3} & 94.6 & \underline{97.1} & 95.8 \\
PersonalCommunication & 81.3 & 67.8 & 58.2 & 55.9 & 87.0 & 87.2 & 68.2 & 63.2 & 59.8 & 78.2 & 59.1 & \underline{95.0} & \textbf{96.9} & 93.2 & 94.5 \\
ProductReview & 88.8 & 73.0 & 54.1 & 58.9 & 95.9 & 95.8 & 50.9 & 66.3 & 62.9 & 76.5 & \underline{99.0} & \textbf{99.5} & 93.7 & 98.1 & 98.8 \\
Religious & 55.8 & 55.1 & 61.3 & 85.0 & 87.3 & 85.6 & 85.4 & 80.5 & 73.7 & 85.4 & 96.1 & \textbf{99.6} & 81.1 & 97.9 & \underline{99.1} \\
Sports & 81.1 & 66.7 & 79.5 & 79.9 & 93.4 & 92.9 & 77.2 & 56.0 & 59.7 & 69.4 & 80.8 & 96.5 & 96.3 & \textbf{98.7} & \underline{97.5} \\
TechnicalWriting & 92.9 & 78.5 & 75.1 & 65.6 & 98.9 & 98.6 & 73.3 & 81.6 & 55.6 & 92.7 & 96.9 & \textbf{100.0} & \underline{99.4} & \textbf{100.0} & \textbf{100.0} \\
TravelTourism & 92.9 & 78.5 & 75.1 & 65.6 & 98.9 & 98.6 & 73.3 & 81.6 & 53.2 & 85.1 & 99.4 & \underline{99.8} & 94.0 & \textbf{100.0} & \textbf{100.0} \\
\midrule
Average & 85.6 & 78.5 & 66.3 & 65.6 & 96.1 & 95.8 & 72.0 & 69.5 & 64.3 & 78.4 & 92.6 & \textbf{98.7} & 94.4 & 97.3 & \underline{98.0} \\
\bottomrule
\end{tabular}
\caption{\textbf{AUC scores of various detectors for detecting text generated by Gemini 1.5 Pro.}}
\label{tab:diverse-gemini-15-pro}
\end{table*}

\begin{table*}[t]
\centering
\small
\setlength{\tabcolsep}{1pt}
\renewcommand{\arraystretch}{1.0}
\begin{tabular}{llcccccccccc}
\toprule
\multirow{2}{*}{Source} & \multirow{2}{*}{Method}
& \multicolumn{2}{c}{{OpenAI GPT-5.6}}
& \multicolumn{2}{c}{{Claude Sonnet 5}}
& \multicolumn{2}{c}{{Llama-4 Maverick}}
& \multicolumn{2}{c}{{DeepSeek-V4 Pro}}
& \multicolumn{2}{c}{{Avg.}} \\
\cmidrule(lr){3-4} \cmidrule(lr){5-6} \cmidrule(lr){7-8} \cmidrule(lr){9-10} \cmidrule(lr){11-12}
 &  & AUC & F1 & AUC & F1 & AUC & F1 & AUC & F1 & AUC & F1 \\
\midrule
OpenAI GPT-5.6 & LRR & 41.78 & 15.81 & 53.60 & 20.31 & 88.89 & 76.10 & 27.17 & 4.43 & 52.86 & 29.16 \\
 & Likelihood & 47.97 & 64.65 & 57.99 & 66.90 & 93.36 & 69.13 & 37.52 & 64.60 & 59.21 & 66.32 \\
 & IDE & 29.75 & 0.20 & 23.10 & 0.00 & 44.89 & 1.59 & 42.08 & 15.34 & 34.96 & 4.28 \\
 & BARTScore & 75.84 & 69.51 & 76.12 & 68.54 & 95.27 & 87.54 & 69.66 & 60.80 & 79.22 & 71.60 \\
 & FDGPT & 48.15 & 26.81 & 57.51 & 40.93 & 98.31 & 91.61 & 60.45 & 43.11 & 66.10 & 50.61 \\
 & Binoculars & 63.99 & 54.86 & 71.32 & 62.40 & \underline{99.51} & 91.36 & 74.47 & 67.28 & 77.32 & 68.97 \\
\cmidrule(lr){2-12}
 & RoBERTa & 55.28 & 56.15 & 55.10 & 57.76 & 91.20 & 76.53 & 58.01 & 57.41 & 64.90 & 61.96 \\
 & RADAR & 50.56 & 68.22 & 47.09 & 65.66 & 95.52 & 69.74 & 59.13 & 69.42 & 63.08 & 68.26 \\
 & ADGPT & 61.03 & 55.94 & 73.75 & 68.14 & 94.64 & 83.01 & 58.11 & 51.09 & 71.89 & 64.54 \\
 & Raidar & 93.90 & 86.78 & 90.09 & 80.04 & 75.18 & 50.63 & 93.19 & 86.02 & 88.09 & 75.87 \\
 & ImBD & 99.43 & 95.96 & \textbf{99.51} & \textbf{96.65} & \textbf{99.94} & \textbf{97.94} & 98.47 & 93.65 & \underline{99.34} & \textbf{96.05} \\
\cmidrule(lr){2-12}
 & RepreGuard & \underline{99.63} & \underline{97.35} & 97.67 & \underline{91.06} & 99.02 & \underline{94.84} & \underline{99.23} & \textbf{95.46} & 98.89 & \underline{94.68} \\
 & \textsc{Ours} & \textbf{99.74} & \textbf{99.55} & \underline{99.29} & 82.10 & 99.29 & 85.16 & \textbf{99.57} & \underline{93.73} & \textbf{99.47} & 90.13 \\
\midrule
Claude Sonnet 5 & LRR & 41.78 & 31.68 & 53.60 & 43.28 & 88.89 & 79.96 & 27.17 & 9.74 & 52.86 & 41.16 \\
 & Likelihood & 47.97 & 39.91 & 57.99 & 48.74 & 93.36 & 83.59 & 37.52 & 19.12 & 59.21 & 47.84 \\
 & IDE & 29.75 & 66.67 & 23.10 & 66.53 & 44.89 & 66.49 & 42.08 & 66.56 & 34.96 & 66.56 \\
 & BARTScore & 75.84 & 70.41 & 76.12 & 70.54 & 95.27 & 85.64 & 69.66 & 63.51 & 79.22 & 72.52 \\
 & FDGPT & 48.15 & 34.77 & 57.51 & 45.36 & 98.31 & 88.27 & 60.45 & 48.71 & 66.10 & 54.28 \\
 & Binoculars & 63.99 & 56.00 & 71.32 & 63.51 & 99.51 & 90.28 & 74.47 & 68.10 & 77.32 & 69.47 \\
\cmidrule(lr){2-12}
 & RoBERTa & 55.28 & 58.60 & 55.10 & 60.50 & 91.20 & 75.01 & 58.01 & 58.34 & 64.90 & 63.11 \\
 & RADAR & 50.56 & 68.37 & 47.09 & 66.26 & 95.52 & 69.40 & 59.13 & 69.20 & 63.08 & 68.31 \\
 & ADGPT & 48.96 & 32.58 & 59.37 & 44.95 & 98.39 & 90.82 & 59.68 & 43.65 & 66.60 & 53.00 \\
 & Raidar & 92.99 & 85.73 & 91.67 & 83.53 & 74.83 & 59.94 & 90.86 & 83.30 & 87.59 & 78.13 \\
 & ImBD & 97.68 & 89.33 & \underline{99.82} & \underline{98.32} & \textbf{99.82} & \underline{97.91} & 98.46 & 93.39 & 98.95 & 94.74 \\
\cmidrule(lr){2-12}
 & RepreGuard & \underline{99.93} & \underline{98.59} & 99.72 & 98.14 & \underline{99.68} & \textbf{98.28} & \textbf{99.79} & \textbf{97.66} & \underline{99.78} & \textbf{98.17} \\
 & \textsc{Ours} & \textbf{99.95} & \textbf{98.85} & \textbf{99.93} & \textbf{98.95} & 99.56 & 93.35 & \underline{99.77} & \underline{96.99} & \textbf{99.80} & \underline{97.03} \\
\midrule
Llama-4 Maverick & LRR & 41.78 & 23.35 & 53.60 & 33.73 & 88.89 & 80.38 & 27.17 & 6.48 & 52.86 & 35.98 \\
 & Likelihood & 47.97 & 20.29 & 57.99 & 27.08 & 93.36 & 85.60 & 37.52 & 7.80 & 59.21 & 35.19 \\
 & IDE & 29.75 & 9.43 & 23.10 & 8.51 & 44.89 & 29.94 & 42.08 & 28.55 & 34.96 & 19.11 \\
 & BARTScore & 75.84 & 61.91 & 76.12 & 57.50 & 95.27 & 89.78 & 69.66 & 51.32 & 79.22 & 65.13 \\
 & FDGPT & 48.15 & 10.96 & 57.51 & 24.54 & 98.31 & 93.70 & 60.45 & 24.72 & 66.10 & 38.48 \\
 & Binoculars & 63.99 & 19.98 & 71.32 & 33.01 & 99.51 & 97.69 & 74.47 & 35.67 & 77.32 & 46.59 \\
\cmidrule(lr){2-12}
 & RoBERTa & 55.28 & 16.80 & 55.10 & 7.48 & 91.20 & 86.12 & 58.01 & 32.50 & 64.90 & 35.72 \\
 & RADAR & 50.56 & 19.46 & 47.09 & 15.82 & 95.52 & 87.56 & 59.13 & 31.28 & 63.08 & 38.53 \\
 & ADGPT & 46.50 & 9.05 & 56.24 & 21.68 & 98.43 & 93.96 & 59.34 & 20.64 & 65.13 & 36.33 \\
 & Raidar & 63.59 & 41.70 & 71.93 & 49.12 & 92.17 & 84.36 & 79.06 & 63.33 & 76.69 & 59.63 \\
 & ImBD & 79.30 & 29.84 & 90.66 & 53.87 & \textbf{99.94} & \underline{99.10} & 86.71 & 54.79 & 89.15 & 59.40 \\
\cmidrule(lr){2-12}
 & RepreGuard & \underline{97.62} & \underline{82.44} & \underline{93.96} & \underline{76.50} & \underline{99.87} & 98.65 & \underline{96.68} & \underline{78.70} & \underline{97.03} & \underline{84.07} \\
 & \textsc{Ours} & \textbf{98.26} & \textbf{86.62} & \textbf{94.47} & \textbf{81.86} & 99.80 & \textbf{99.35} & \textbf{98.31} & \textbf{84.19} & \textbf{97.71} & \textbf{88.00} \\
\midrule
DeepSeek-V4 Pro & LRR & 41.78 & 5.22 & 53.60 & 7.60 & 88.89 & 59.03 & 27.17 & 2.16 & 52.86 & 18.50 \\
 & Likelihood & 47.97 & 66.05 & 57.99 & 67.08 & 93.36 & 67.64 & 37.52 & 66.23 & 59.21 & 66.75 \\
 & IDE & 29.75 & 0.20 & 23.10 & 0.00 & 44.89 & 1.98 & 42.08 & 15.82 & 34.96 & 4.50 \\
 & BARTScore & 75.84 & 70.55 & 76.12 & 71.07 & 95.27 & 83.60 & 69.66 & 65.97 & 79.22 & 72.80 \\
 & FDGPT & 48.15 & 32.28 & 57.51 & 43.71 & 98.31 & 89.18 & 60.45 & 46.19 & 66.10 & 52.84 \\
 & Binoculars & 63.99 & 53.29 & 71.32 & 59.57 & \underline{99.51} & \underline{92.24} & 74.47 & 66.33 & 77.32 & 67.86 \\
\cmidrule(lr){2-12}
 & RoBERTa & 55.28 & 47.05 & 55.10 & 51.21 & 91.20 & 80.66 & 58.01 & 51.43 & 64.90 & 57.59 \\
 & RADAR & 50.56 & 64.02 & 47.09 & 60.52 & 95.52 & 72.73 & 59.13 & 69.26 & 63.08 & 66.63 \\
 & ADGPT & 52.99 & 8.52 & 40.53 & 2.53 & 1.99 & 0.00 & 43.97 & 0.59 & 34.87 & 2.91 \\
 & Raidar & 92.64 & 84.91 & 89.78 & 78.92 & 76.47 & 57.41 & 95.74 & 89.31 & 88.66 & 77.64 \\
 & ImBD & 97.36 & 87.56 & \textbf{99.54} & \textbf{95.37} & \textbf{99.97} & \textbf{98.81} & \underline{99.57} & \underline{96.68} & \underline{99.11} & \textbf{94.61} \\
\cmidrule(lr){2-12}
 & RepreGuard & \underline{98.15} & \underline{93.12} & 96.04 & 88.64 & 96.19 & 88.89 & 99.40 & 96.41 & 97.44 & 91.76 \\
 & \textsc{Ours} & \textbf{99.74} & \textbf{97.13} & \underline{99.24} & \underline{89.28} & 98.71 & 87.72 & \textbf{99.78} & \textbf{99.14} & \textbf{99.37} & \underline{93.32} \\
\bottomrule
\end{tabular}
\caption{\textbf{Detection performance on text generated by frontier LLMs following the DetectRL benchmark.} For each source LLM block, the detector is calibrated on the source training set and evaluated on the test sets of all target generators.}
\label{tab:multi-llm-sota}
\end{table*}

\begin{table*}[!htbp]
\centering
\small
\setlength{\tabcolsep}{2pt}
\renewcommand{\arraystretch}{1.0}
\begin{tabular}{l*{11}{c}}
\toprule
\multirow{2}{*}{Generator}
& \multicolumn{5}{c}{Zero-shot}
& \multicolumn{3}{c}{Fine-tuned}
& \multicolumn{3}{c}{Post-hoc} \\
\cmidrule(lr){2-6}
\cmidrule(lr){7-9}
\cmidrule(lr){10-12}
& LRR & Like. & IDE & FDGPT & Bino.
& RoBERTa & RADAR & ImBD
& RepreG. & ProSSD & \textsc{Ours} \\
\midrule
Mistral-7B
 & 75.7/67.6 & 85.3/76.2 & 36.7/15.3 & 95.9/89.5 & 99.6/97.2
 & 75.0/65.1 & 95.8/87.9 & 99.0/95.7
 & \underline{99.7}/97.2 & 99.6/\underline{98.0}
 & \textbf{99.8}/\textbf{99.1} \\
Qwen2.5-7B
 & 72.3/64.5 & 79.2/73.6 & 40.1/14.0 & 95.2/88.5 & 99.4/96.8
 & 69.7/61.8 & 95.0/86.9 & 97.8/91.5
 & 99.4/96.7 & \underline{99.6}/\underline{98.1}
 & \textbf{99.9}/\textbf{99.2} \\
phi-4
 & 44.8/9.0 & 56.4/59.6 & 31.4/0.0 & 67.5/63.3 & 91.2/82.7
 & 53.7/63.9 & 90.4/81.6 & 97.3/90.6
 & 99.8/98.3 & \underline{99.8}/\underline{99.4}
 & \textbf{99.9}/\textbf{99.4} \\
Qwen3.8-27B
 & 36.5/66.7 & 43.5/61.9 & 29.2/0.0 & 65.9/56.7 & 83.3/72.6
 & 52.1/48.6 & 79.8/73.4 & 99.3/96.6
 & 99.4/96.3 & \underline{99.7}/\underline{98.5}
 & \textbf{99.8}/\textbf{99.3} \\
Llama-3.3-70B
 & 93.0/85.6 & 96.1/88.8 & 41.9/11.9 & 99.7/97.6
 & \textbf{99.9}/\textbf{99.5}
 & 94.2/89.5 & 99.0/95.2 & 99.9/98.6
 & \underline{99.9}/98.6 & 99.6/\underline{99.4}
 & 99.8/\textbf{99.5} \\
Gemma-4-31B
 & 44.4/65.4 & 56.3/64.2 & 31.5/0.0 & 79.9/72.0 & 93.1/86.0
 & 58.4/63.5 & 84.2/76.8 & 98.8/94.9
 & 99.0/95.1 & \underline{99.7}/\underline{98.3}
 & \textbf{100.0}/\textbf{99.4} \\
gpt-oss-120b
 & 28.6/0.0 & 35.9/66.6 & 24.3/66.7 & 61.2/50.6 & 77.9/69.0
 & 55.7/64.9 & 57.5/59.7 & 99.2/95.8
 & 99.7/97.9 & \underline{99.9}/\underline{99.3}
 & \textbf{100.0}/\textbf{99.8} \\
GLM-4.7
 & 43.6/12.9 & 53.8/59.1 & 28.3/66.7 & 67.8/59.0 & 83.5/73.9
 & 53.0/55.9 & 79.5/71.7 & 98.4/93.5
 & 98.9/95.0 & \underline{99.5}/\underline{97.9}
 & \textbf{99.8}/\textbf{99.1} \\
MiMo-V2.6
 & 29.0/0.0 & 36.4/0.4 & 39.2/0.0 & 53.7/41.9 & 65.2/59.2
 & 53.9/50.1 & 78.1/73.4 & 98.0/93.0
 & 97.9/92.3 & \underline{99.4}/\underline{97.0}
 & \textbf{99.7}/\textbf{98.5} \\
MiniMax-M3
 & 48.3/35.0 & 54.7/45.2 & 24.4/66.7 & 67.1/55.3 & 84.2/75.8
 & 54.4/58.4 & 67.8/51.6 & 97.4/91.7
 & 98.8/94.5 & \underline{98.9}/\underline{97.0}
 & \textbf{99.6}/\textbf{98.2} \\
\midrule
Average
 & 51.6/40.7 & 59.8/59.6 & 32.7/24.1 & 75.4/67.4 & 87.7/81.3
 & 62.0/62.2 & 82.7/75.8 & 98.5/94.2
 & 99.3/96.2 & \underline{99.6}/\underline{98.3}
 & \textbf{99.8}/\textbf{99.2} \\
\bottomrule
\end{tabular}
\caption{\textbf{In-distribution detection performance across
10 open-source LLM generators.}
Each cell reports AUC/F1 (\%) when the detector is calibrated
and evaluated on text from the same generator.
\textbf{Bold} and \underline{underlined} indicate the best
and second-best results for each metric, respectively,
before rounding.}
\label{tab:opensource-llm-id}
\end{table*}

\begin{table*}[!htbp]
\centering
\small
\setlength{\tabcolsep}{2pt}
\renewcommand{\arraystretch}{1.0}
\begin{tabular}{l*{11}{c}}
\toprule
\multirow{2}{*}{Generator}
& \multicolumn{5}{c}{Zero-shot}
& \multicolumn{3}{c}{Fine-tuned}
& \multicolumn{3}{c}{Post-hoc} \\
\cmidrule(lr){2-6}
\cmidrule(lr){7-9}
\cmidrule(lr){10-12}
& LRR & Like. & IDE & FDGPT & Bino.
& RoBERTa & RADAR & ImBD
& RepreG. & ProSSD & \textsc{Ours} \\
\midrule
Mistral-7B
 & 52.9 & 66.4 & 25.0 & 86.3 & \underline{93.2}
 & 67.2 & 85.4 & 88.6
 & \textbf{94.7} & 90.1 & 92.4 \\
Qwen2.5-7B
 & 43.8 & 62.1 & 24.6 & 85.1 & 92.9
 & 62.6 & 84.6 & 83.8
 & 94.6 & \underline{95.7} & \textbf{96.9} \\
phi-4
 & 26.5 & 43.9 & 24.5 & 50.5 & 77.5
 & 43.7 & 79.1 & 75.2
 & 97.0 & \underline{98.4} & \textbf{99.0} \\
Qwen3.8-27B
 & 13.1 & 30.0 & 24.1 & 49.1 & 66.8
 & 44.5 & 64.3 & 74.0
 & 93.0 & \underline{96.2} & \textbf{96.6} \\
Llama-3.3-70B
 & 72.4 & 73.0 & 26.6 & 90.0 & \underline{94.0}
 & 79.2 & 88.0 & \textbf{95.3}
 & 91.5 & 91.7 & 93.9 \\
Gemma-4-31B
 & 19.9 & 42.5 & 23.9 & 63.4 & 78.5
 & 50.0 & 70.7 & 80.2
 & 92.5 & \underline{95.9} & \textbf{96.6} \\
gpt-oss-120b
 & 19.7 & 25.8 & 15.4 & 52.1 & 65.5
 & 44.0 & 35.9 & 73.6
 & 89.0 & \underline{89.8} & \textbf{92.6} \\
GLM-4.7
 & 27.1 & 41.7 & 16.4 & 50.6 & 66.5
 & 44.1 & 64.4 & 73.8
 & 89.1 & \underline{93.9} & \textbf{95.1} \\
MiMo-V2.6
 & 19.5 & 32.5 & 25.2 & 35.9 & 41.2
 & 47.0 & 60.9 & 54.6
 & 86.8 & \underline{92.0} & \textbf{93.4} \\
MiniMax-M3
 & 33.4 & 47.3 & 15.8 & 55.4 & 71.5
 & 45.3 & 55.8 & 80.4
 & 86.7 & \underline{90.5} & \textbf{92.8} \\
\midrule
Average
 & 32.8 & 46.5 & 22.2 & 61.8 & 74.8
 & 52.8 & 68.9 & 78.0
 & 91.5 & \underline{93.4} & \textbf{94.9} \\
\bottomrule
\end{tabular}
\caption{\textbf{Out-of-distribution detection performance
across 10 open-source LLM generators.}
Each cell reports F1 (\%) averaged over settings where the
detector is calibrated on reference text from another
generator within the same group and evaluated on the
specified target generator.}
\label{tab:opensource-llm-ood}
\end{table*}

\begin{table*}[t]
\centering
\small
\setlength{\tabcolsep}{2pt}
\renewcommand{\arraystretch}{1.0}
\begin{tabular}{lcccccccccccccccccc}
\toprule
\multirow{4}{*}{\makecell[l]{Method}}
& \multicolumn{8}{c}{Non-chat models}
& \multicolumn{8}{c}{Chat models}
& \multirow{4}{*}{Avg.} \\
\cmidrule(lr){2-9}\cmidrule(lr){10-17}
& \multicolumn{4}{c}{Greedy}
& \multicolumn{4}{c}{Sampling}
& \multicolumn{4}{c}{Greedy}
& \multicolumn{4}{c}{Sampling} \\
\cmidrule(lr){2-5}\cmidrule(lr){6-9}
\cmidrule(lr){10-13}\cmidrule(lr){14-17}
& \multicolumn{2}{c}{No penalty}
& \multicolumn{2}{c}{With penalty}
& \multicolumn{2}{c}{No penalty}
& \multicolumn{2}{c}{With penalty}
& \multicolumn{2}{c}{No penalty}
& \multicolumn{2}{c}{With penalty}
& \multicolumn{2}{c}{No penalty}
& \multicolumn{2}{c}{With penalty}\\
\cmidrule(lr){2-3}\cmidrule(lr){4-5}\cmidrule(lr){6-7}\cmidrule(lr){8-9}
\cmidrule(lr){10-11}\cmidrule(lr){12-13}\cmidrule(lr){14-15}\cmidrule(lr){16-17}
& AUC & F1 & AUC & F1 & AUC & F1 & AUC & F1
& AUC & F1 & AUC & F1 & AUC & F1 & AUC & F1
& AUC & F1 \\
\midrule
LRR & 97.01 & 92.23 & 80.73 & 74.71 & 83.20 & 79.09 & 40.66 & 47.43
    & 93.21 & 86.19 & 77.38 & 70.18 & 88.91 & 81.69 & 60.65 & 46.08
    & 77.72 & 72.20 \\
Likelihood & 99.65 & 98.20 & 63.81 & 56.71 & 77.82 & 76.70 & 21.23 & 44.86
    & 91.19 & 85.51 & 75.52 & 72.14 & 87.35 & 82.36 & 58.62 & 69.19
    & 71.90 & 73.21 \\
FDGPT & 99.78 & 97.93 & 64.45 & 82.33 & 90.48 & 83.84 & 23.80 & 64.54
    & 99.66 & 97.66 & 85.19 & 82.44 & 99.07 & 96.04 & 62.38 & 54.56
    & 78.10 & 82.42 \\

Binoculars & 99.84 & \textbf{99.58} & 71.10 & 62.78 & 92.42 & 85.45 & 8.57 & 22.29
    & 99.93 & \textbf{99.72} & 90.90 & 90.06 & 99.75 & \textbf{99.11} & 71.74 & 66.98
    & 79.28 & 78.25 \\
\midrule

RoBERTa & 98.92 & 97.24 & 75.12 & 70.55 & 85.89 & 80.11 & 79.06 & 75.26
    & 94.55 & 88.17 & 77.83 & 68.92 & 91.67 & 84.68 & 64.68 & 55.01
    & 83.47 & 77.49 \\

RADAR & 96.13 & 90.93 & 83.38 & 78.26 & 74.65 & 68.35 & 64.04 & 49.42
    & 96.03 & 91.04 & 89.25 & 83.66 & 95.25 & 89.98 & 84.08 & 76.48
    & 85.35 & 78.52 \\
ADGPT & \underline{99.91} & 99.03 & 95.81 & \underline{92.99} & \textbf{99.47} & \textbf{97.57} & \underline{97.69} & \underline{94.95}
    & 99.71 & 98.17 & 98.88 & 95.11 & 99.43 & 97.66 & 83.16 & 76.17
    & \underline{96.76} & \underline{93.96} \\
\midrule
RepreGuard & 99.82 & 98.83 & \underline{96.56} & 90.58 & 80.54 & 73.44 & 91.76 & 83.80
    & \underline{99.95} & \underline{99.35} & \underline{99.21} & \underline{96.64} & \underline{99.78} & 98.17 & \underline{95.05} & \underline{89.54}
    & 95.33 & 91.29 \\
\textsc{Ours} & \textbf{99.97} & \underline{99.55} & \textbf{99.93} & \textbf{99.07} & \underline{94.25} & \underline{87.36} & \textbf{99.77} & \textbf{97.99}
    & \textbf{99.96} & 99.20 & \textbf{99.93} & \textbf{99.10} & \textbf{99.87} & \underline{98.60} & \textbf{99.75} & \textbf{98.07}
    & \textbf{99.18} & \textbf{97.37} \\
\bottomrule
\end{tabular}%
\caption{\textbf{Detection performance across sampling strategies and repetition penalties.} AUC and $\text{F}_1$ scores are averaged over the corresponding generator families: non-chat models (Mistral, MPT, and GPT-2) and chat models (Llama-Chat, Mistral-Chat, and MPT-Chat).}
\label{tab:sampling-repetition}
\end{table*}

\begin{table*}[t]
\centering
\setlength{\tabcolsep}{4pt}
\renewcommand{\arraystretch}{1.0}
\begin{tabular}{lccccccccc}
\toprule
Method
& 20
& 40
& 60
& 80
& 100
& 120
& 140
& 160
& Avg. \\
\midrule

LRR & 56.74 & 54.99 & 59.53 & 59.92 & 61.70 & 60.29 & 64.11 & 58.99 & 59.53 \\
Likelihood & 61.14 & 58.79 & 64.66 & 64.88 & 66.56 & 65.30 & 67.85 & 65.14 & 64.29 \\
IDE & 54.91 & 51.73 & 41.37 & 36.29 & 32.74 & 32.52 & 32.65 & 29.95 & 39.02 \\
FDGPT & 57.95 & 56.32 & 64.11 & 64.39 & 65.55 & 65.21 & 68.77 & 68.00 & 63.79 \\
Binoculars & 63.85 & 66.45 & 74.94 & 74.35 & 77.08 & 79.17 & 82.22 & 81.34 & 74.93 \\
\midrule
RoBERTa & 49.19 & 57.41 & 59.31 & 58.23 & 60.35 & 61.44 & 65.75 & 68.41 & 60.01 \\

RADAR & 47.01 & 44.30 & 47.82 & 52.61 & 60.71 & 64.76 & 69.85 & 73.86 & 57.62 \\
ADGPT & 64.08 & 65.14 & 71.13 & 73.00 & 73.81 & 74.48 & 78.48 & 78.57 & 72.34 \\
ImBD & 68.10 & \underline{87.27} & \underline{94.71} & \underline{95.35} & \textbf{97.77} & \textbf{98.50} & \underline{98.53} & \textbf{99.14} & \underline{92.42} \\

\midrule
RepreGuard & \underline{77.59} & 85.08 & 88.89 & 88.89 & 91.34 & 93.16 & 93.61 & 94.09 & 89.08 \\
\textsc{Ours} & \textbf{81.10} & \textbf{90.82} & \textbf{95.13} & \textbf{96.15} & \underline{97.75} & \underline{97.50} & \textbf{98.55} & \underline{98.26} & \textbf{94.41} \\

\bottomrule
\end{tabular}
\caption{\textbf{AUC scores for sequence lengths below the calibration length (180 words)}}
\label{tab:varying-length-shorter}
\end{table*}

\begin{table*}[t]
\centering
\setlength{\tabcolsep}{4pt}
\renewcommand{\arraystretch}{1.0}
\begin{tabular}{lcccccccccc}
\toprule
Method
& 200
& 220
& 240
& 260
& 280
& 300
& 320
& 340
& 360
& Avg. \\
\midrule

LRR & 60.00 & 58.81 & 63.32 & 62.58 & 65.27 & 67.57 & 75.21 & 78.76 & 82.03 & 68.17 \\
Likelihood & 67.12 & 64.32 & 67.29 & 67.42 & 69.86 & 69.56 & 74.64 & 76.91 & 79.14 & 70.70 \\
IDE & 29.03 & 30.93 & 31.17 & 25.75 & 26.90 & 30.10 & 35.86 & 34.86 & 41.05 & 31.74 \\
FDGPT & 72.96 & 69.40 & 73.77 & 73.17 & 76.74 & 75.35 & 79.97 & 85.10 & 86.72 & 77.02 \\
Binoculars & 84.22 & 82.98 & 86.24 & 85.41 & 87.68 & 88.62 & 89.42 & 92.91 & 94.00 & 87.94 \\

\midrule
RoBERTa & 75.48 & 79.34 & 77.79 & 81.84 & 82.61 & 82.97 & 82.81 & 84.98 & 85.51 & 81.48 \\
RADAR & 82.22 & 80.99 & 82.26 & 81.35 & 83.45 & 83.99 & 86.14 & 87.95 & 89.83 & 84.24 \\
ADGPT & 83.58 & 79.56 & 84.58 & 84.35 & 85.64 & 86.07 & 87.91 & 91.96 & 93.15 & 86.31 \\
ImBD & \textbf{99.66} & \textbf{99.61} & \textbf{99.75} & \textbf{99.75} & \textbf{99.73} & \textbf{99.91} & \textbf{99.98} & \textbf{99.88} & \textbf{99.89} & \textbf{99.79} \\

\midrule
RepreGuard & 97.25 & 96.33 & 96.97 & 97.43 & 98.15 & 98.52 & 99.03 & 99.40 & 99.35 & 98.05 \\
\textsc{Ours} & \underline{99.57} & \underline{99.40} & \underline{99.36} & \underline{99.45} & \underline{99.71} & \underline{99.44} & \underline{99.77} & \underline{99.80} & \underline{99.56} & \underline{99.56} \\

\bottomrule
\end{tabular}
\caption{\textbf{AUC scores for sequence lengths above the calibration length (180 words)}}
\label{tab:varying-length-longer}
\end{table*}

\begin{table*}[t]
\centering
\small
\setlength{\tabcolsep}{4pt}
\renewcommand{\arraystretch}{1.15}
\begin{tabular}{lcccc}
\toprule
\multirow{2}{*}{Method}
& \multicolumn{2}{c}{{ArXiv}}
& \multicolumn{2}{c}{{XSum}} \\
\cmidrule(lr){2-3} \cmidrule(lr){4-5}
 & AUROC & F1 & AUROC & F1 \\
\midrule
LRR & 66.18$\pm$1.24 (+32.35) & 54.56$\pm$1.51 (+39.14) & 48.10$\pm$1.35 (+51.76) & 35.35$\pm$1.68 (+62.83) \\
Likelihood & 62.87$\pm$1.28 (+35.66) & 52.68$\pm$1.56 (+41.02) & 43.56$\pm$1.37 (+56.30) & 36.55$\pm$1.65 (+61.63) \\
IDE & 68.59$\pm$1.17 (+29.94) & 58.66$\pm$1.37 (+35.04) & 75.60$\pm$1.14 (+24.26) & 63.56$\pm$1.39 (+34.62) \\
BART & 53.96$\pm$1.31 (+44.57) & 44.55$\pm$1.56 (+49.14) & 50.90$\pm$1.38 (+48.96) & 42.29$\pm$1.67 (+55.90) \\
FDGPT & 67.98$\pm$1.24 (+30.55) & 57.87$\pm$1.52 (+35.83) & 58.78$\pm$1.34 (+41.08) & 49.69$\pm$1.58 (+48.49) \\
\midrule
RoBERTa & 68.90$\pm$1.16 (+29.63) & 48.52$\pm$1.65 (+45.18) & 76.56$\pm$1.08 (+23.30) & 69.20$\pm$1.22 (+28.98) \\
Binoculars & 78.99$\pm$1.09 (+19.54) & 73.30$\pm$1.21 (+20.40) & 72.66$\pm$1.22 (+27.20) & 68.24$\pm$1.32 (+29.94) \\
RADAR & 92.76$\pm$0.60 (+5.77) & 85.28$\pm$0.89 (+8.41) & 98.98$\pm$0.16 (+0.88) & 94.57$\pm$0.51 (+3.62) \\
ADGPT & 80.46$\pm$1.00 (+18.06) & 71.30$\pm$1.20 (+22.40) & 49.63$\pm$1.37 (+50.22) & 44.11$\pm$1.64 (+54.07) \\
Raidar & 83.05$\pm$0.91 (+15.47) & 73.58$\pm$1.08 (+20.12) & 92.47$\pm$0.58 (+7.39) & 84.05$\pm$0.85 (+14.13) \\
ImBD & \underline{97.97$\pm$0.27 (+0.56)} & \underline{93.54$\pm$0.56 (+0.16)} & \underline{99.29$\pm$0.13 (+0.56)} & 95.89$\pm$0.47 (+2.29) \\
\midrule
RepreGuard & 96.50$\pm$0.35 (+2.03) & 89.47$\pm$0.71 (+4.23) & 98.38$\pm$0.26 (+1.48) & 94.87$\pm$0.52 (+3.31) \\
ProSSD & 95.12$\pm$0.49 (+3.41) & 89.51$\pm$0.71 (+4.19) & 99.04$\pm$0.23 (+0.82) & \underline{97.02$\pm$0.39 (+1.16)} \\
\textsc{Ours} & \textbf{98.53$\pm$0.21} & \textbf{93.70$\pm$0.55} & \textbf{99.86$\pm$0.04} & \textbf{98.18$\pm$0.30} \\
\bottomrule
\toprule
\multirow{2}{*}{Method}
& \multicolumn{2}{c}{{Writing}}
& \multicolumn{2}{c}{{Review}} \\
\cmidrule(lr){2-3} \cmidrule(lr){4-5}
 & AUROC & F1 & AUROC & F1 \\
\midrule
LRR & 52.89$\pm$1.34 (+46.59) & 34.02$\pm$1.69 (+63.11) & 70.37$\pm$1.20 (+29.49) & 61.53$\pm$1.43 (+36.69) \\
Likelihood & 59.36$\pm$1.34 (+40.13) & 53.00$\pm$1.52 (+44.13) & 70.64$\pm$1.23 (+29.22) & 64.35$\pm$1.43 (+33.87) \\
IDE & 20.02$\pm$1.01 (+79.47) & 0.82$\pm$0.41 (+96.31) & 48.55$\pm$1.30 (+51.30) & 32.24$\pm$1.70 (+65.98) \\
FDGPT & 71.94$\pm$1.20 (+27.55) & 63.33$\pm$1.44 (+33.80) & 75.76$\pm$1.16 (+24.10) & 70.62$\pm$1.26 (+27.60) \\
Binoculars & 85.78$\pm$0.92 (+13.71) & 81.95$\pm$0.97 (+15.18) & 87.07$\pm$0.86 (+12.79) & 81.35$\pm$0.97 (+16.87) \\
\midrule
RoBERTa & 69.84$\pm$1.12 (+29.65) & 68.62$\pm$0.87 (+28.51) & 78.68$\pm$1.03 (+21.17) & 71.31$\pm$1.08 (+26.91) \\
RADAR & 82.88$\pm$0.95 (+16.60) & 75.66$\pm$1.09 (+21.47) & 95.03$\pm$0.49 (+4.83) & 89.82$\pm$0.72 (+8.40) \\
BART & 60.53$\pm$1.32 (+38.96) & 52.01$\pm$1.57 (+45.12) & 73.26$\pm$1.14 (+26.59) & 64.61$\pm$1.37 (+33.61) \\
ADGPT & 81.28$\pm$0.99 (+18.21) & 72.27$\pm$1.19 (+24.86) & 83.98$\pm$0.99 (+15.87) & 78.93$\pm$1.06 (+19.29) \\
Raidar & 79.48$\pm$0.99 (+20.01) & 70.83$\pm$1.08 (+26.30) & 87.88$\pm$0.75 (+11.98) & 79.34$\pm$0.96 (+18.88) \\
ImBD & 99.21$\pm$0.13 (+0.28) & 95.40$\pm$0.46 (+1.73) & 99.57$\pm$0.08 (+0.28) & 95.96$\pm$0.41 (+2.26) \\
\midrule
RepreGuard & 98.14$\pm$0.26 (+1.35) & 93.79$\pm$0.55 (+3.34) & 99.36$\pm$0.15 (+0.49) & \underline{97.40$\pm$0.37 (+0.82)} \\
ProSSD & \underline{99.24$\pm$0.17 (+0.25)} & \underline{96.70$\pm$0.42 (+0.43)} & \underline{99.63$\pm$0.10 (+0.22)} & 97.29$\pm$0.38 (+0.93) \\
\textsc{Ours} & \textbf{99.49$\pm$0.12} & \textbf{97.13$\pm$0.39} & \textbf{99.85$\pm$0.05} & \textbf{98.22$\pm$0.30} \\
\bottomrule
\end{tabular}
\caption{\textbf{Statistical significance test for multi domain datasets.} Each cell reports AUROC/F1 as the document-bootstrap mean $\pm$ std, followed in parentheses by $\Delta$ vs \textsc{Ours}. Values in \%.}
\label{tab:multi-domain-significance-writing-review}
\end{table*}

\section{Code and Data}

\paragraph{Code}
Our implementation of \textsc{Synergy} is detailed in Section~\ref{sec:method} and Appendix~\ref{sec:pseudo}. Built in Python using PyTorch, Hugging Face Transformers, spaCy, and scikit-learn, the codebase is modularly designed so that each detector, dataset preprocessor, and evaluation protocol can be executed independently. All source code required to reproduce our experiments, ablations, and figures will be released under an open-source license upon publication. In the interim, the complete codebase, ananymized link to preprocessed datasets, and raw evaluation results are included in the anonymized supplementary material.

\paragraph{Data}
All datasets used for our main results are drawn from publicly available benchmarks: DetectRL \citep{wu2024detectrl} (covering arXiv, XSum, Yelp, and Writing Prompts, including its adversarial suite), the RAID decoding-strategy benchmark \citep{dugan2024raid}, and the L2D benchmark \citep{zhou2026l2d}. Additionally, we introduce a new evaluation dataset (Appendix~\ref{app:frontier-generators}) consisting of texts produced from the DetectRL human prompts across four frontier models: GPT-5.6 Luna, Claude Sonnet 5, Llama-4 Maverick, and DeepSeek-V4 Pro. This new dataset will also be made publicly available alongside our codebase.

\paragraph{Compute and Reproducibility}
The computing infrastructure, environment dependencies, and hyperparameter configurations are documented in Section~\ref{sec:experiments} and Appendix~\ref{app:system-settings}. All reported metrics are fully deterministic: \textsc{Synergy} operates on frozen encoder and parser representations without gradient-based fine-tuning. The only estimated quantities are the closed-form relation statistics in Eqs.~\eqref{eq:rel-mean}--\eqref{eq:rel-weight}, which are computed deterministically from the reference split and require no random seeds.

\clearpage

\end{document}